\newif\ifneurips
\neuripstrue

\ifneurips
  \documentclass{article}
  \usepackage[preprint,nonatbib]{styles/neurips_2026}
\else
  \documentclass[twoside]{article}
  \usepackage{styles/aistats2027}
\fi
\ifneurips
  \newcommand{\byvenue}[2]{#1}
\else
  \newcommand{\byvenue}[2]{#2}
\fi

\newif\ifdraft
\drafttrue

\usepackage[utf8]{inputenc} %
\usepackage[T1]{fontenc}    %
\usepackage{hyperref}       %
\usepackage{url}            %
\usepackage{booktabs}       %
\usepackage{nicefrac}       %
\usepackage{microtype}      %
\usepackage{soul} %
\usepackage{url}
\usepackage{amsmath, amsfonts}
\usepackage{graphicx}
\usepackage{comment} 
\usepackage{tabularx}
\usepackage{tabulary}
\usepackage{multirow}
\usepackage{csquotes}
\usepackage[dvipsnames]{xcolor}
\usepackage{booktabs}
\usepackage{caption}
\usepackage{subcaption}
\usepackage{cleveref}
\usepackage{siunitx}
\usepackage{algorithm}
\usepackage{algpseudocode}

\ifdraft
\fi

\usepackage[numbers, sort&compress]{natbib}
\ifneurips\else

\fi
\ifneurips
\title{Multivariate Functional Approximation Neural Networks}
\author{
  Daniel Grzenda \\
  University of Chicago \\
  \texttt{grzenda@uchicago.edu} \\
  \And
  David Lenz \\
  Argonne National Laboratory \\
  \And
  Kyle Chard \\
  Argonne National Laboratory \\
  University of Chicago \\
  \And
  Ian Foster \\
  Argonne National Laboratory \\
  University of Chicago \\
  \And
  Tom Peterka \\
  Argonne National Laboratory \\
}
\fi

\begin{document}

\ifneurips\else
\twocolumn[
\aistatstitle{Multivariate Functional Approximation Neural Networks}

\aistatsauthor{ Daniel Grzenda \And David Lenz \And Kyle Chard \And Ian Foster \And Tom Peterka }

\aistatsaddress{ University of Chicago \And Argonne National Laboratory }
]
\fi

\ifdraft
  \newcommand{\daniel}[1]{{\textcolor{teal}{\textbf{Daniel:}~\enquote{#1}}}}
  \newcommand{\david}[1]{{\textcolor{cyan}{\textbf{David:}~\enquote{#1}}}}
  \newcommand{\ian}[1]{{\textcolor{orange}{\textbf{Ian:}~\enquote{#1}}}}
  \newcommand{\tom}[1]{{\textcolor{purple}{\textbf{Tom:}~\enquote{#1}}}}
  \newcommand{\kyle}[1]{{\textcolor{blue}{\textbf{Kyle:}~\enquote{#1}}}}
  \newcommand{\fix}[1]{{\textcolor{red}{\textbf{FIXME:}~\enquote{#1}}}}
\else
  \newcommand{\daniel}[1]{}
  \newcommand{\david}[1]{}
  \newcommand{\ian}[1]{}
  \newcommand{\tom}[1]{}
  \newcommand{\kyle}[1]{}
  \newcommand{\fix}[1]{}
\fi

\renewcommand{\sectionautorefname}{Section}
\renewcommand{\subsectionautorefname}{Section}
\renewcommand{\subsubsectionautorefname}{Section}

\newcommand{\mfann}{\emph{MFANN}}

\ifneurips
\maketitle
\fi

\begin{abstract}
We present the Multivariate Functional Approximation Neural Network (MFANN), an architecture that combines the principles of multivariate functional approximation (MFA) with iterative optimization techniques from the neural network literature. 
MFA is a data modeling, compression, and visualization tool that uses the tensor product of B-spline functions to build continuous and differentiable representations of input data. 
We extend MFA to a stochastic, mini-batch optimization setting, periodically updating spline-based models rather than numerically solving for the representation. 
\mfann{} maintains the sparsity and finite support of MFA while enabling the stochastic mini-batch training used for neural networks. 
Our analyses show that \mfann{} models can competitively fit complex analytical functions and real-world scientific data, while exhibiting a distinctive spectral bias and locality induced by the underlying splines. 
We further show that \mfann{} is less prone to overfitting and to forgetting under shifts in its training data, both problems common to implicit neural representations. 
\end{abstract}

\section{Introduction}

Neural networks are widely-used to approximate complex, high-dimensional functions, achieving impressive performance across a broad spectrum of applications, including compression, numerical analysis, and visualization \citep{hornik1991approximation, hinton2006reducing, mildenhall2021nerf}. Their successful generalization across domains is often attributed to the theory of universal function approximation \citep{cybenko1989approximation}. While classical universality results establish the existence of accurate approximations, practitioners still decide how to parameterize, represent, or optimize functions, and how inductive biases emerge from architectural choices. In many scientific and geometric settings, signals of interest are naturally continuous functions %
defined over spatial or spatiotemporal domains, motivating representations that operate directly in coordinate space rather than on discretized samples.

Implicit Neural Representations (INRs) are neural networks that map spatial or spatiotemporal coordinates directly to signal values, thereby modeling a signal as a parameterized continuous function. 
Unlike discrete representations tied to fixed grids, INRs inherit the approximation guarantees of universal function classes while offering continuity, resolution-independence, and flexible inductive biases through architectural choices such as sinusoidal \citep{sitzmann2020implicit}, Fourier \citep{tancik2020fourier}, or spline-based parameterizations \citep{liu2024kan}. 
Some architectures introduce functional structure through input-feature projections \citep{tancik2020fourier}, while others embed functionals directly within the network's nonlinearities \citep{sitzmann2020implicit}.

In contrast, traditional multivariate functional approximation (MFA) is a continuous regression model that represents complex functions as combinations of basis splines \citep{peterka2018foundations}. These spline models are fit using direct numerical methods, achieving optimal solutions when the problem is well-conditioned. MFA models are a readily interpretable data representation, but their use is constrained to problems where direct numerical solvers are tractable; this requires, for instance, that all training data is available at train time. %

Progressive iterative approximation (PIA) was proposed to make the process of fitting spline representations iterative and more robust to numerical instability~\citep{deng2014progressive}. Through repeated refinements, PIA incrementally improves a function approximation by adjusting local components of a spline or polynomial basis. 
However, applications of PIA~\citep{rios2022lspia} have often been limited to relatively low-dimensional or straightforward tasks, raising the question of whether these principles can scale to complex, high-dimensional analytical functions and challenging real-world data. 

Here, we introduce the Multivariate Functional Approximation Neural Network (\mfann{}), a progressive, iterative approach to solving an MFA model that uses stochastic optimizers commonly used in the neural network literature. We demonstrate that combining MFA with iterative stochastic optimization yields a neural network that is simple to train, has a geometric representation, and is more robust to common limitations of neural networks in functional approximation. We also demonstrate \mfann's ability to fit both complex analytical functions and real-world scientific data. Our work characterizes the training behavior of these B-spline-based models and their key differences from traditional neural networks. Our contributions include:

\begin{itemize} 

\item \textbf{Iterative Training of MFA.}
We create a new iterative procedure for training MFA models from batches of data. 
Unlike MFA, which requires a direct factorization of a large global matrix, our approach trains from mini-batches, which makes it applicable to online learning. %

\item \textbf{MFANN Training Characterization.}
We derive intuitive heuristics to optimize MFA-inspired networks iteratively. %
We study both hyperparameters used in the building of MFA (i.e., number of control points and spline degree) and those common to neural network architectures (i.e., learning rate and batch size).

\item \textbf{Comparative Analysis with MFA and INRs.}
We compare \mfann{} against implicit neural representation models (INRs), and multi-layer perceptrons (MLPs) \citep{rumelhart1986learning}. 
We show that \mfann{} is less susceptible to common errors in using neural networks (i.e., overfitting). %

\item \textbf{Scaling Behavior and Scientific Applications.}
We extend our analysis of \mfann{} beyond the one-dimensional analytical functions commonly found in the PIA and LSPIA literature \citep{deng2014progressive,rios2022lspia}. We show \mfann{} can model 
both complex two-dimensional analytical functions and a real-world scientific dataset of 6.5 million points.

\end{itemize}

\section{Related Work}

\noindent\textbf{Implicit Neural Representations.} 
In computer graphics, computational geometry, and signal processing, implicit neural representations (INRs) have proven effective for representing continuous functions and geometric shapes. Popular examples include neural implicit shape representations such as DeepSDF~\citep{park2019deepsdf} and Occupancy Networks~\citep{mescheder2019occupancy}, as well as Neural Radiance Fields (NeRF)~\citep{mildenhall2021nerf} and adaptive coordinate networks (ACORN)~\citep{martel2021acorn} for scene rendering. The key insight in these works is that a neural network can serve as a compact continuous map from spatial coordinates (or higher-dimensional inputs) to a target signal, density, or color value. INRs can be broadly categorized into two categories based on where the functional basis is applied: projection-first models and nonlinearity-embedded models. 
Projection-first INRs embed coordinates into explicit feature spaces prior to learning, including deterministic Fourier features \citep{tancik2020fourier,mildenhall2021nerf}, randomized Fourier features approximating shift-invariant kernels \citep{rahimi2007random}, and learned multi-resolution hash-grid projections \citep{muller2022instant,takikawa2022variable}.
In contrast, nonlinearity-embedded INRs induce their functional basis directly through the network’s activation functions or internal nonlinear parameterizations, without relying on a fixed coordinate projection stage. Sinusoidal representation networks (SIREN) embed oscillatory structure directly into the activation function \citep{sitzmann2020implicit}. Wavelet-inspired implicit networks (WIRE) introduce localized frequency responses through structured nonlinearities \citep{saragadam2023wire}. Factorized implicit neural representations (F-INRs) decompose high-dimensional signals into low-rank or separable components parameterized by nonlinear neural functions learning multivariate structure through composition \citep{chen2023factor,vemuri2025finr}.

\vspace{1ex}

\noindent\textbf{Spline-based Approximation:} 
Classical approaches to multivariate approximation, such as splines, radial basis functions (RBFs), and polynomial-based methods, have long been studied in numerical analysis~\citep{buhmann2000radial}. Splines, in particular, have proven effective for surface reconstruction and interpolation~\citep{rogers2000introduction}. 
There is a long history of fitting functions to data using spline-based models. Progressive iterative approximation (PIA) showed that these models could be fit using iterative optimization~\citep{lin2004constructing,lin2005totally}. \citet{deng2014progressive} relaxed the requirement of PIA to have as many control points as input points and showed this new method was equivalent to the least squares solution. More recently, \citet{rios2022lspia} showed that LSPIA is equivalent to traditional gradient descent and demonstrated that a variant of LSPIA with parameter correction can be cast as a neural network optimization problem. 
Multivariate functional approximation (MFA), which uses the tensor product of non-uniform rational basis splines, has shown promise for representing data in scientific applications~\citep{peterka2018foundations}. 
Recent advancements extend these methods through hierarchical or adaptive mechanisms~\citep{lenz2023customizable,peterka2023towards,lenz2023fourier}, enabling more precise approximations with fewer parameters. 
These MFA methods solve for the control points with direct or Krylov least-squares solvers, whose cost limits their applicability to large problems.

\noindent\textbf{Spline-based Neural Networks:} 
Seminal work in functional approximation theory includes that of Kolmogorov and Arnold on representing multivariate continuous functions as compositions of univariate functions and summations~\citep{kolmogorov1957representations,arnol1959representation}. Spline theory has also been an important building block for function approximation, providing stable and flexible bases for representing smooth functions~\citep{deboor1976splines}. More recently, spline theory has provided a useful framework for understanding neural network representations~\citep{rahaman2019spectral,unser2019representer,balestriero2018spline,parhi2022kinds}. 
Spline methods have also been applied to neural network construction. Spline bases have been used as a learnable feature space in image registration~\citep{sideri2024sinr} and in geometric deep learning~\citep{fey2018splinecnn}. 
\citet{solazzi2000artificial} highlighted the use of splines as nonlinear activations, and \citet{bohra2020learning} demonstrated the effectiveness of making them learnable nonlinearities. 
Kolmogorov-Arnold Networks (KANs)~\citep{xu2024kan,yang2024kolmogorov,liu2024kan2,kiamari2024gkan}, learn a univariate spline representation for each edge in the network. Various forms of functional decomposition KANs have emerged~\citep{somvanshi2024survey}; 
for example, wavelet-based KANs~\citep{bozorgasl2024wav} represent edges with univariate wavelet expansions instead of splines.

\section{Methods}

We show that an iteratively optimized spline-based MFA model can achieve competitive results with MFA solved by direct least squares and with state-of-the-art implicit neural representations (INRs). We show that this iterative approach to MFA can be viewed and optimized as a neural network that uses basis functions as nonlinear projections and is robust to common deep learning problems (i.e., overfitting), making it a promising alternative to traditional neural networks. Below, we formally describe our MFA-inspired neural network, \mfann{}, before presenting implementation details, building on an open-source C++ MFA library~\citep{peterka2018foundations}. 

\ifneurips\else\begin{figure*}[htb]
    \byvenue{}{\centering}
    \byvenue{\begin{subfigure}[t]{0.3\linewidth}}{\begin{subfigure}{0.3\linewidth}}
        \centering
        \includegraphics[width=1\linewidth,trim=5mm 0 0 0,clip]{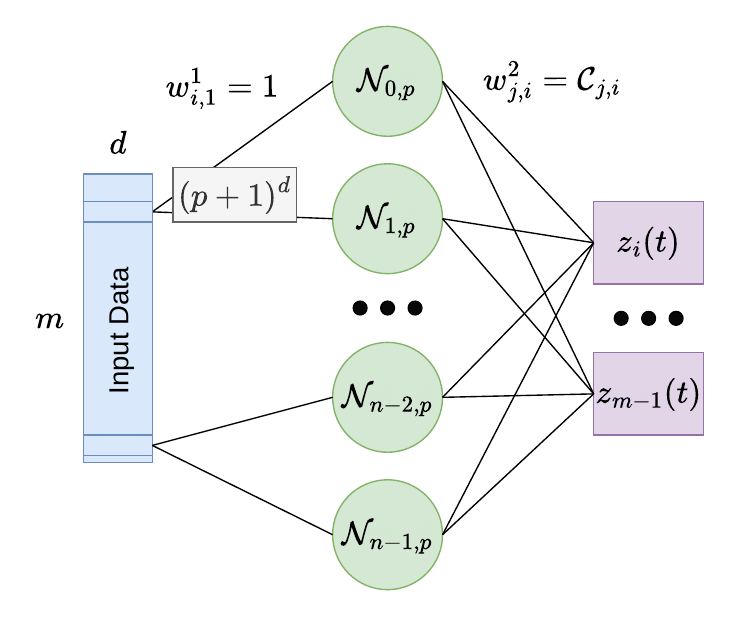}
        \caption{MFANN Network}
        \label{fig:mfann-network}
    \end{subfigure}
    \byvenue{\hfill}{\hspace{0.5cm}}
    \byvenue{\begin{subfigure}[t]{0.65\linewidth}}{\begin{subfigure}{0.55\linewidth}}
        \centering
        \includegraphics[width=1\linewidth]{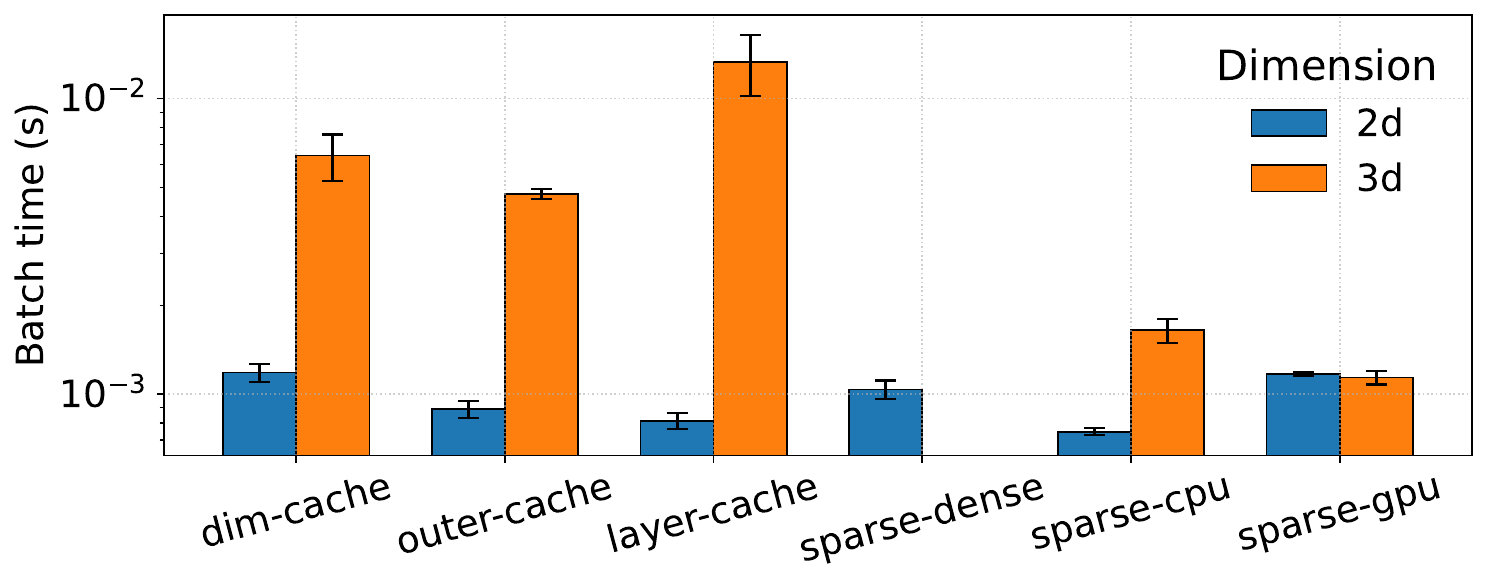}
        \caption{Batch Performance}
        \label{fig:batch-times}
    \end{subfigure}
    \caption{
        \textbf{(a)} The MFANN network. The first layer is a nonlinear projection parameterized by B-spline basis functions. 
        The second layer is a learnable, fully connected linear layer with the identity function as an activation. 
        \textbf{(b)}~Batch times for \mfann{} with different caching strategies. Each dimension is modeled at a 100-point domain using 30 control points. Each experiment was allocated 16 cores, 128 GB of RAM, and a single Nvidia A40 GPU.
    }
    \label{fig:compute-details}
\end{figure*}
\fi

\subsection{Multivariate Functional Approximation}

A d-dimensional function modeled with MFA is built from the tensor products of 1-d basis splines (B-splines). 
MFA builds a representation for both the domain variables (x, y, z, t), and the variables of interest at each point in the domain (e.g., pressure, temperature). A 1-d B-spline representation is fit for each domain parameter and variable parameter.  
Each B-spline is parameterized by the number of control points, knots, and the degree of the component spline. 
The knots of the B-spline can be provided as a parameter or calculated based on the number of control points and the degree of the splines.
The knots partition the normalized dimension between 0.0 and 1.0 and determine which basis functions and control points influence a particular partition of the data. 
The number of knots is $n + p + 1$ by definition, where $n$ is the number of control points and $p$ is the degree chosen for the underlying splines. 
Although the spline degree %
affects the computational complexity of the MFA model, the dominant factors 
are the 
number of control points and the number of dimensions. For example, with $n$ control points per dimension in $d$ dimensions, solving the dense normal equations has time complexity $\mathcal{O}(n^{3d})$ and space complexity $\mathcal{O}(n^{2d})$. 

The control points are individual reference points that make up a control polygon that determines the shape of the B-spline. Although control points do not generally lie on the curve (except in special cases), they still govern the overall shape and position of the B-spline by ``pushing and pulling'' it. Moving one control point affects the shape of only a portion of the curve, giving local control to the curve's shape. As a concrete example, a curve in $\mathbb{R}^2$ can be parameterized as a vector-valued function of a single parameter $u$ such that: $
\mathcal{H}(u) = \sum_{i=0}^{n-1}\mathcal{N}_{i,p}(u)\mathcal{C}_i.
$
Here, $\mathcal{N}_{i,p}$ is $i^{th}$ $p$-degree B-spline basis function and $\mathcal{C}_i$ is the $i^{th}$ control point. This definition of the model can be extended to higher dimensions as a tensor product of multiple parameters $u_1, u_2, \ldots, u_d$.
The basis functions are computed by using the recurrence formula of \citet{cox1972numerical} and \citet{boor1972calculating}. This recursive computation of $\mathcal{N}_{i,p}$ has computational complexity $\mathcal{O}(p^2)$.
To solve for the control points $\mathcal{C}_i$ in the best-fit spline, we must solve a linear least-squares optimization problem $(N^TN)P=R$, where $R$ is computed from the input data points and the basis functions. In the following MFA experiments, this optimization problem is solved either by LU decomposition or by iterative Krylov subspace optimization.

\subsection{MFA Neural Networks}
\label{sec:mfa-neural-network}

To construct the \mfann{} model, we use the observation that the basis splines applied to each weight of the control points ($\mathcal{N}_{i,p}(u)\mathcal{C}_i$) is a projection from the input space to ``B-spline space.'' Based on this observation, we can construct a two-layer neural network equivalent to the MFA model (see \autoref{fig:mfann-network}). The first layer is a projection of input data to ``B-spline space.'' This is done by combining an identity linear layer with the evaluation of the basis splines for each piece of input data. Here, the basis splines act as the nonlinear activation of the first layer. Due to the sparsity of the basis functions, for each input point, there will be $(p+1)^{d}$ neurons with nonzero activations. The second layer is a fully connected layer 
to the output space, where each weight is equivalent to a control point in the original MFA model. Our implementation also adds an output bias, which is redundant: because the B-spline basis functions sum to one at every point, a constant offset can equally be represented by shifting all control points. Because of the projection to the ``B-spline space,'' the model already contains a nonlinearity, and the activation of the second layer can be removed without limiting the model's expressivity. 

\ifneurips\fi

\subsection{\mfann{} Training}

To fit an MFA model, we must construct an $m\times n$ matrix, where $m$ is the number of grid points and $n$ is the number of control points. As $n$ must increase with $m$ to model a dataset well, MFA is computationally expensive in large domains or those with many dimensions. The MFA software solves the optimization using sparse matrices to manage the computational complexity. Since \mfann{} uses a stochastic iterative optimization method, this large matrix would be part of the computations many times. 
In \autoref{sec:computing_mfann} we explore both dense and sparse caching approaches.

\subsection{Computing \mfann{}}
\label{sec:computing_mfann}

Caching the basis functions and their intermediates greatly speeds up training, and it does not affect \mfann{}'s ability to decode at arbitrary locations afterwards. We compare three dense caching strategies with two sparse ones (details in \autoref{appendixB}). The dense strategies cache the 1-d basis functions of each dimension (``dim-cache''), their outer product at each grid point (``outer-cache''), or the whole first layer as a dense $m \times n$ matrix (``layer-cache''). They do not scale to larger domains or dimensions and cannot be moved to the GPU effectively because of their memory use.
The sparse strategies use the sparsity of \mfann{}'s activations: each input point has $(p+1)^{d}$ nonzero activations in the first layer, so we store the layer as a sparse $m \times n$ matrix \citep{yang2018design}. ``Sparse-dense'' converts the rows of each batch to dense before the multiplication, which does not scale well beyond two dimensions, while ``sparse-cpu'' and ``sparse-gpu'' keep the batch sparse. \autoref{fig:batch-times} shows that the sparse formats are much faster and that ``sparse-gpu'' scales best to three dimensions, so we use it for the rest of the paper.

\section{Experiments}
\label{sec:evaluation}

\byvenue{\begin{figure*}[t]}{\begin{figure*}[htb]}
    \centering
    
    \includegraphics[width=\byvenue{0.9}{0.8}\linewidth]{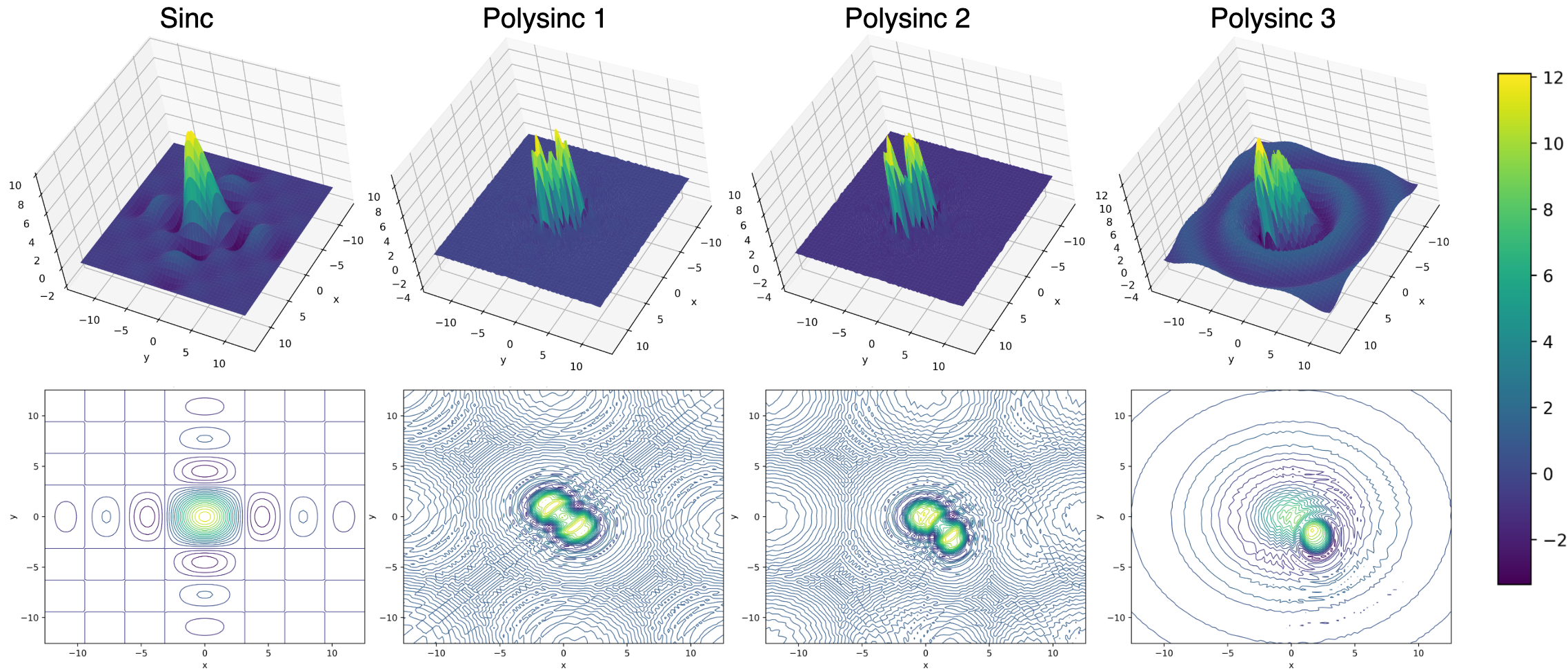}
    \caption{
   Analytic functions used for evaluation. The Sinc function (left) is characterized by a low-frequency signal that is both smooth and differentiable at every point. Polysinc 1 and Polysinc 2 have high-frequency signals. Polysinc 1 is symmetric about the origin and Polysinc 2 has higher levels of interference. Polysinc 3 contains both high- and low-frequency signals. In each case the domain of both $x$ and $y$ is restricted to $[-4\pi , 4\pi ]$, sampled on a 100$\times$100 grid; the formulas are given in \autoref{appendixE}. 
    }
    \label{fig:datasets}
\end{figure*}

\ifneurips\else\begin{table*}[htb]
  \centering
  \begin{minipage}[b]{\byvenue{0.45}{0.47}\textwidth}
    \centering
    \footnotesize
    \setlength{\tabcolsep}{3pt}
    \caption{RMSE of MFA and \mfann{} for increasing numbers of control points on the Sinc dataset (degree 3). \mfann{} models are trained with a learning rate of 0.1, using Adagrad (\mfann{}-A, batch size 512) for 5,000 epochs or SGD (\mfann{}-S, batch size 1), whose runs reached our 12-hour time limit after 1,400 to 3,500 of their 5,000 epochs.}
    \label{tab:control_points}
    \begin{tabular}{cccc}
        \toprule
        Ctrl Points & \mfann{}-A & \mfann{}-S & MFA \\
        \midrule
        10$\times$10 & $5.83\mathrm{e}^{-2}$ & $6.23\mathrm{e}^{-2}$ & $4.80\mathrm{e}^{-2}$ \\
        30$\times$30 & $4.80\mathrm{e}^{-5}$ & $4.85\mathrm{e}^{-5}$ & $3.73\mathrm{e}^{-5}$ \\
        50$\times$50 & $5.01\mathrm{e}^{-6}$ & $4.34\mathrm{e}^{-6}$ & $3.33\mathrm{e}^{-6}$ \\
        70$\times$70 & $8.39\mathrm{e}^{-7}$ & $5.18\mathrm{e}^{-6}$ & $5.42\mathrm{e}^{-7}$ \\
        90$\times$90 & $2.11\mathrm{e}^{-6}$ & $4.48\mathrm{e}^{-5}$ & $2.43\mathrm{e}^{-10}$ \\
        \bottomrule
    \end{tabular}
  \end{minipage}
  \byvenue{\hfill}{\hspace{0.5cm}}
  \begin{minipage}[b]{\byvenue{0.45}{0.47}\textwidth}
    \caption{RMSE of MFA and \mfann{} for increasing degree on the Sinc dataset with 30$\times$30 control points. Training as in \autoref{tab:control_points}; the SGD runs stopped after 930 to 3,300 of their 5,000 epochs.}
    \label{tab:degree}
    \centering
    \footnotesize
    \setlength{\tabcolsep}{3pt}
    \begin{tabular}{cccc}
        \toprule
        Degree & \mfann{}-A & \mfann{}-S & MFA \\
        \midrule
        1 & $2.14\mathrm{e}^{-3}$ & $2.28\mathrm{e}^{-3}$ & $1.71\mathrm{e}^{-3}$ \\
        2 & $3.05\mathrm{e}^{-4}$ & $3.08\mathrm{e}^{-4}$ & $2.35\mathrm{e}^{-4}$ \\
        3 & $4.82\mathrm{e}^{-5}$ & $4.86\mathrm{e}^{-5}$ & $3.73\mathrm{e}^{-5}$ \\
        4 & $8.60\mathrm{e}^{-6}$ & $2.07\mathrm{e}^{-5}$ & $6.81\mathrm{e}^{-6}$ \\
        5 & $2.37\mathrm{e}^{-6}$ & $9.80\mathrm{e}^{-5}$ & $1.40\mathrm{e}^{-6}$ \\
        6 & $2.05\mathrm{e}^{-5}$ & $5.39\mathrm{e}^{-5}$ & $3.28\mathrm{e}^{-7}$ \\
        \bottomrule
    \end{tabular}
  \end{minipage}
\end{table*}
\fi

We demonstrate \mfann{} characteristics on both analytical functions and real-world scientific datasets. %
We use four analytical functions for analysis, as shown in \autoref{fig:datasets}. We selected these functions to evaluate the model's ability to fit high- and low-frequency noise with varying levels of interference. Sinc ($sin(x)/x$) is the simplest: it is smooth, differentiable, and characterized by a low-frequency signal. The Polysinc~1 (Psinc1) and Polysinc~2 (Psinc2) functions allow us to evaluate \mfann{} with higher-frequency signals, where Polysinc~2 has more interference between signals. Finally, Polysinc~3 (Psinc3) enables us to evaluate \mfann{} on a dataset containing both high- and low-frequency signals.

\subsection{MFA Hyperparameters}
\label{sec:mfa-params}

The two most important parameters for defining an MFA model are the number of control points and the degree of the splines. Below, we analyze the impact of these MFA hyperparameters on \mfann{} by fitting the Sinc function with 10,000 input points (100x100 grid). To compare hyper-parameters we use both standard SGD (\mfann{}-S) and Adagrad optimizers (\mfann-A). Further ablation of \mfann{} optimizer choices can be found in \autoref{appendixA}.

The number of control points used to define MFA-based models has a direct impact on the model's expressivity. The number of control points affects the number of knots that define the spline. A spline with more knots will have greater expressivity due to the model's increased resolution. With more knots, the spans are smaller, leading to basis functions that have control over a smaller proportion of the domain. 
\autoref{tab:control_points} shows that more control points improve the fit up to 70$\times$70 control points with Adagrad and up to 50$\times$50 with SGD. Larger models converge more slowly, so beyond these sizes the \mfann{} error rises within our training budget, while the directly solved MFA keeps improving.  

\ifneurips\fi

\ifneurips\else

\begin{figure*}[htb]
    \centering
    \begin{subfigure}[t]{0.33\linewidth}
        \centering
        \includegraphics[width=0.7\linewidth]{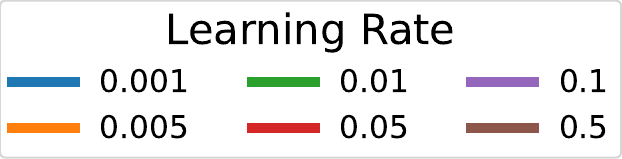}
    \end{subfigure}
    \begin{subfigure}[t]{0.64\linewidth}
        \centering
        \includegraphics[width=1\linewidth]{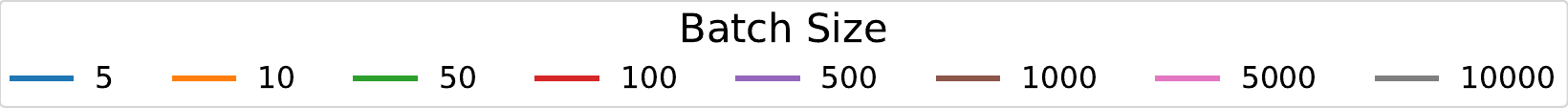}
    \end{subfigure}

    \vspace{0.1em}
    \centering
    \begin{subfigure}[t]{\byvenue{0.32}{0.30}\linewidth}
        \centering
        \includegraphics[width=\linewidth]{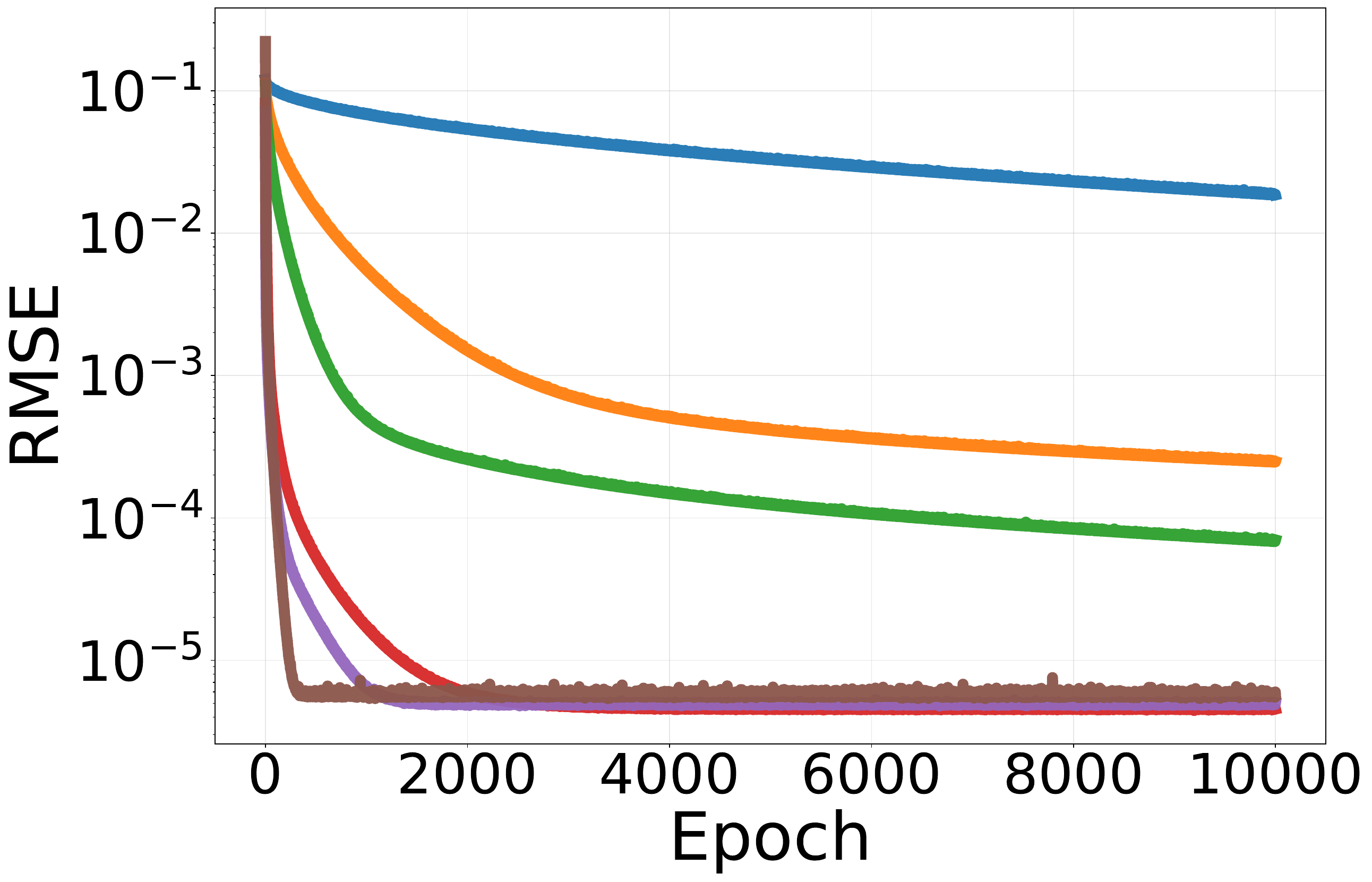}
        \caption{Learning Rate}
        \label{fig:learning_rate_adagrad}
    \end{subfigure}
    \hfill
    \begin{subfigure}[t]{\byvenue{0.33}{0.30}\linewidth}
        \centering
        \includegraphics[width=\linewidth]{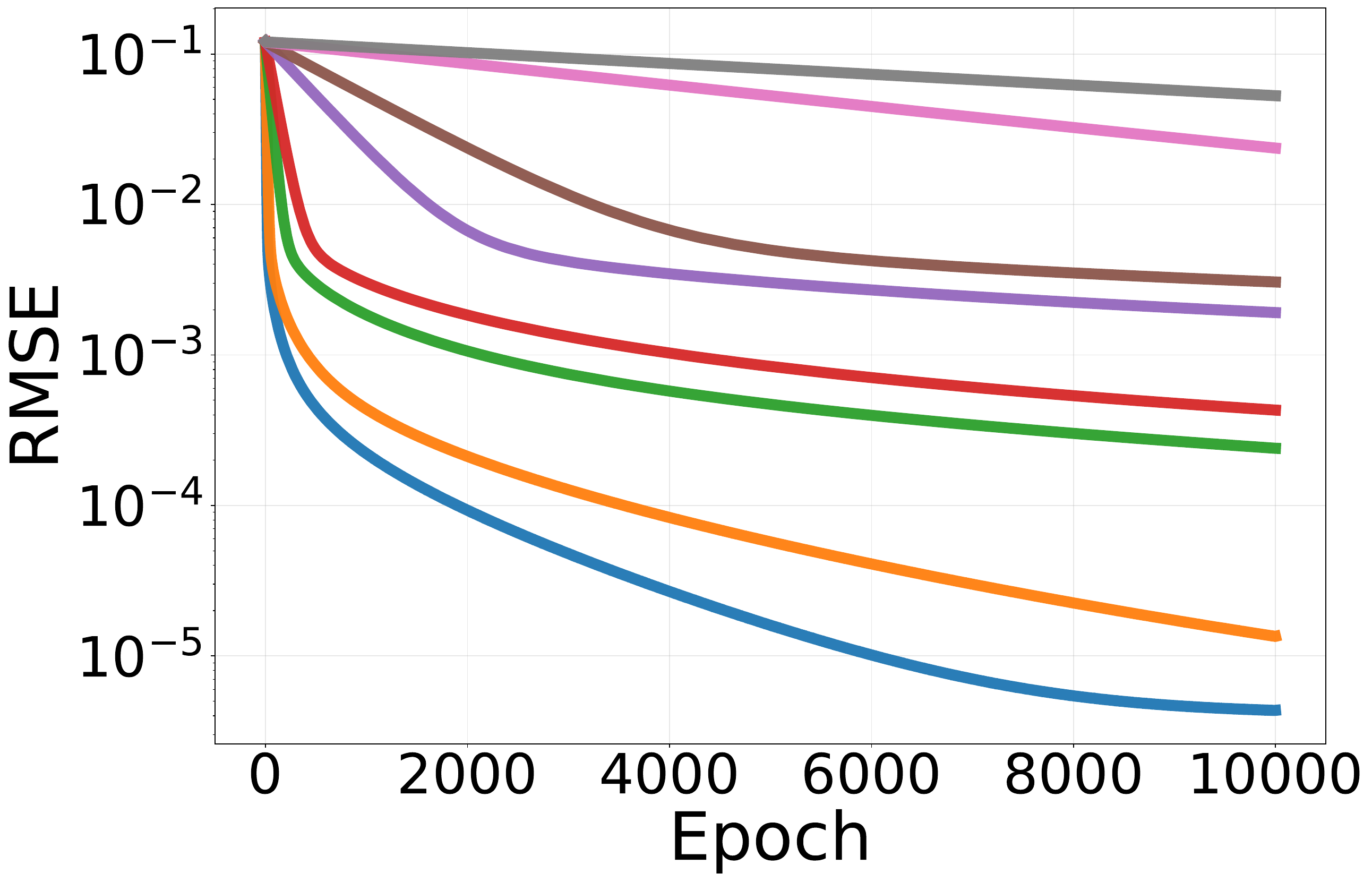}
        \caption{Batch Size - SGD}
        \label{fig:batch_size_sgd}
    \end{subfigure}
    \hfill
    \begin{subfigure}[t]{\byvenue{0.33}{0.30}\linewidth}
        \centering
        \includegraphics[width=\linewidth]{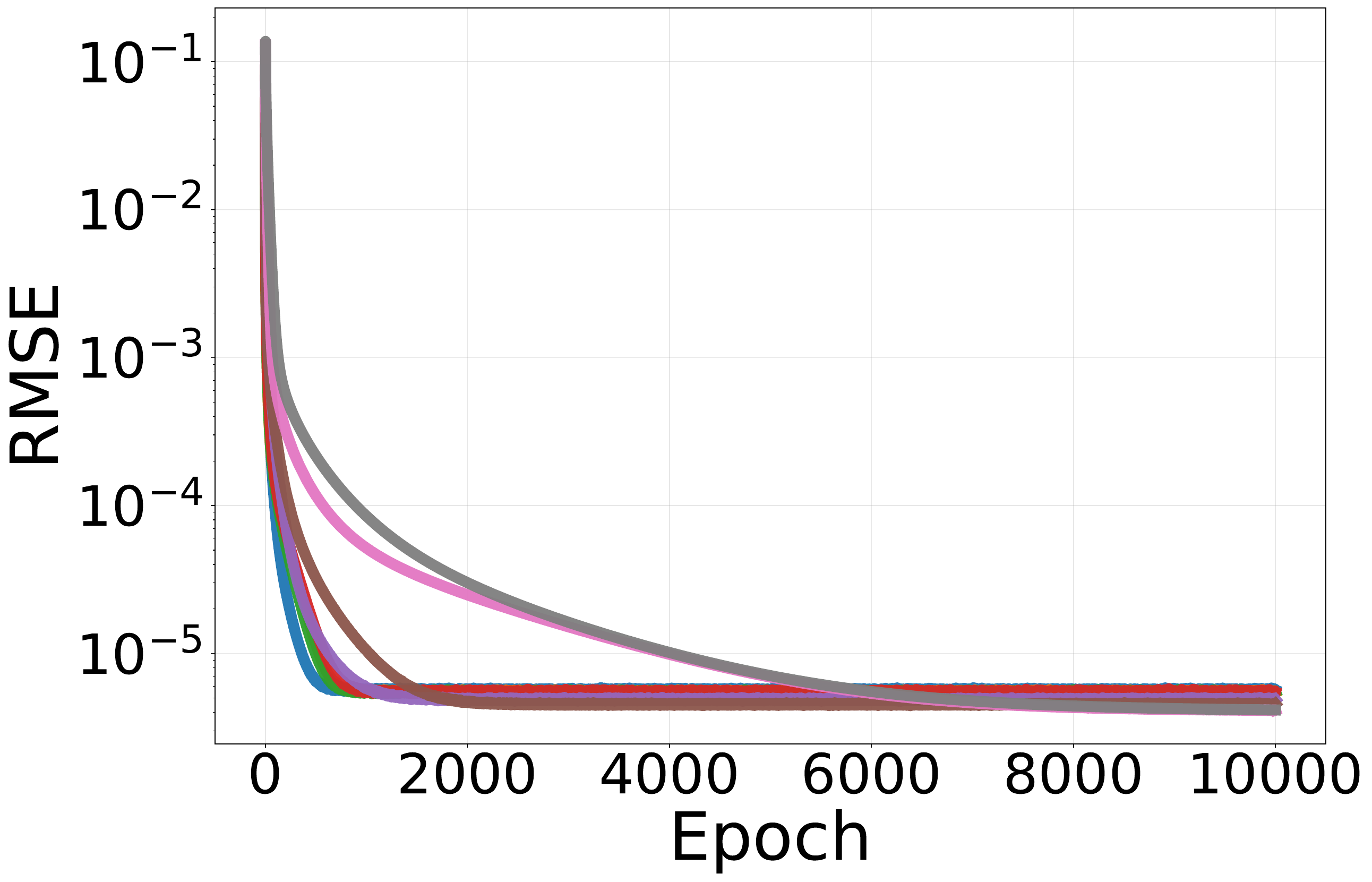}
        \caption{Batch Size - Adagrad}
        \label{fig:batch_size_adagrad}
    \end{subfigure}

    \caption{
        Learning rate and batch size experiments. RMSE plots over 10,000 epochs when training \mfann{} on the Sinc dataset. All models were trained with degree 3, and control points of (50x50).
        \textbf{(a)}: Various learning rates using Adagrad.
        \textbf{(b)}: Various batch sizes using SGD. 
        \textbf{(c)}: Various batch sizes using Adagrad. 
    }
    \label{fig:hyperparameters}
\end{figure*}\fi

The degree of the underlying splines controls the sparsity of an \mfann{} model. For each input point on a grid, the model will have $(p+1)^d$ nonzero activations, where $p$ is the degree and $d$ is the number of dimensions. As shown in \autoref{tab:degree}, raising the degree improves the fit up to degree 5 with Adagrad and degree 4 with SGD, since more nonzero activations and weights give the spline greater expressivity. At higher degrees the \mfann{} error rises again while MFA's keeps falling, which again points to slower convergence rather than a lack of expressivity.
In \autoref{appendixC}, we present an ablation of the effect of the degree parameter on learning rate and batch size.

\subsection{Neural Network Hyperparameters}
\label{sec:nn-hyper}

Next, we examine the effect of two important neural network training hyperparameters, learning rate and batch size, on the training process of \mfann{}. In iterative gradient optimizers, the learning rate (usually denoted $\eta$) determines the size of the optimizer's step in the direction of the gradients. If too low, training will take a long time; if too high, training may become unstable \citep{ruder2016overviewsgd}. 
\autoref{fig:learning_rate_adagrad} shows how the learning rate affects the training dynamics of \mfann{} with the Adagrad optimizers. We observe that generally a higher learning rate is better for \mfann{} models until training becomes unstable. This trend holds for SGD as well, although SGD takes longer to converge.

Batch size controls the number of updates a model receives per epoch, as well as the stability of those updates given a representative sample of the data.
We find %
that batch size affects \mfann{} differently depending on the optimizer.
For SGD (see \autoref{fig:batch_size_sgd}), a lower batch size converges faster than larger batch sizes. For Adagrad (see \autoref{fig:batch_size_adagrad}), a lower batch size trains faster, but larger batch sizes reach the best approximation. 

\ifneurips

\begin{figure*}[htb]
    \centering
    \begin{subfigure}[t]{0.33\linewidth}
        \centering
        \includegraphics[width=0.7\linewidth]{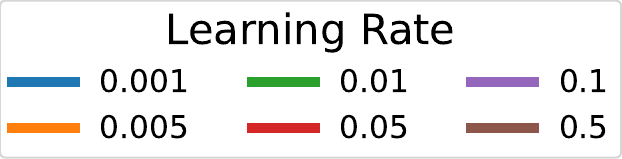}
    \end{subfigure}
    \begin{subfigure}[t]{0.64\linewidth}
        \centering
        \includegraphics[width=1\linewidth]{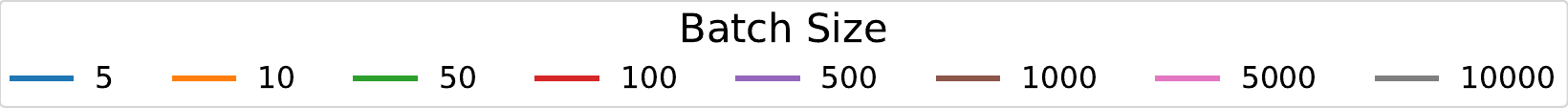}
    \end{subfigure}

    \vspace{0.1em}
    \centering
    \begin{subfigure}[t]{\byvenue{0.32}{0.30}\linewidth}
        \centering
        \includegraphics[width=\linewidth]{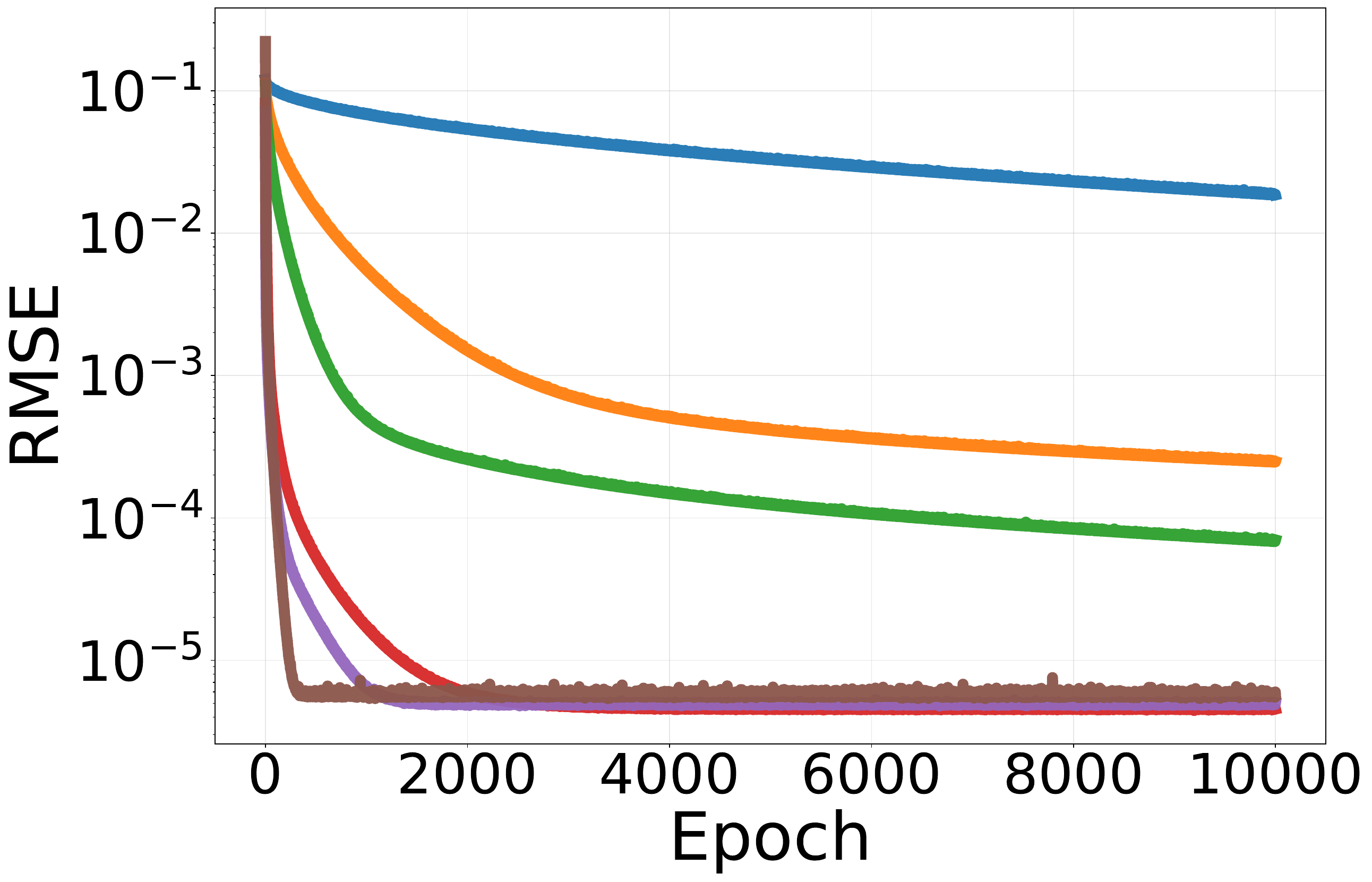}
        \caption{Learning Rate}
        \label{fig:learning_rate_adagrad}
    \end{subfigure}
    \hfill
    \begin{subfigure}[t]{\byvenue{0.33}{0.30}\linewidth}
        \centering
        \includegraphics[width=\linewidth]{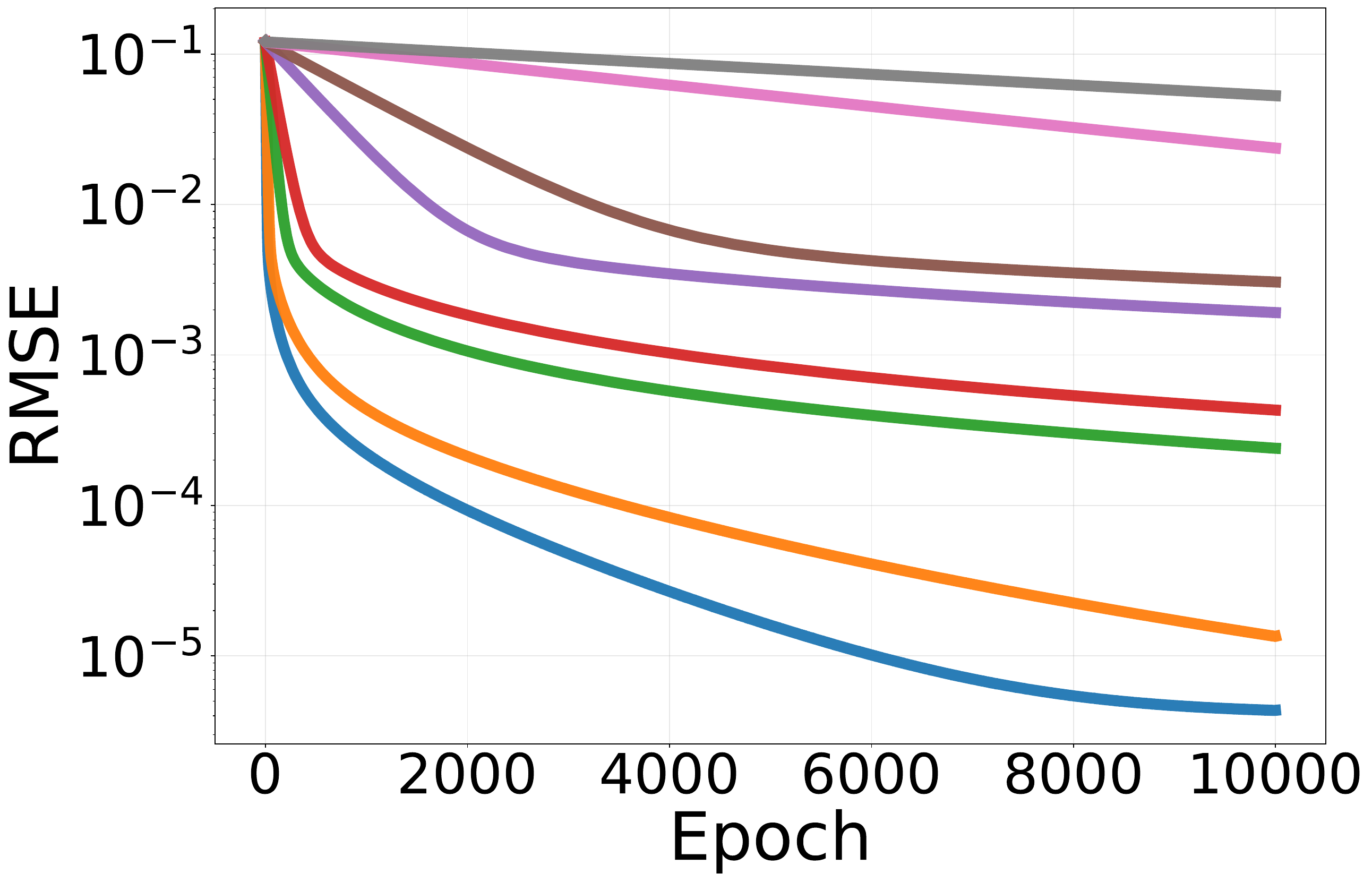}
        \caption{Batch Size - SGD}
        \label{fig:batch_size_sgd}
    \end{subfigure}
    \hfill
    \begin{subfigure}[t]{\byvenue{0.33}{0.30}\linewidth}
        \centering
        \includegraphics[width=\linewidth]{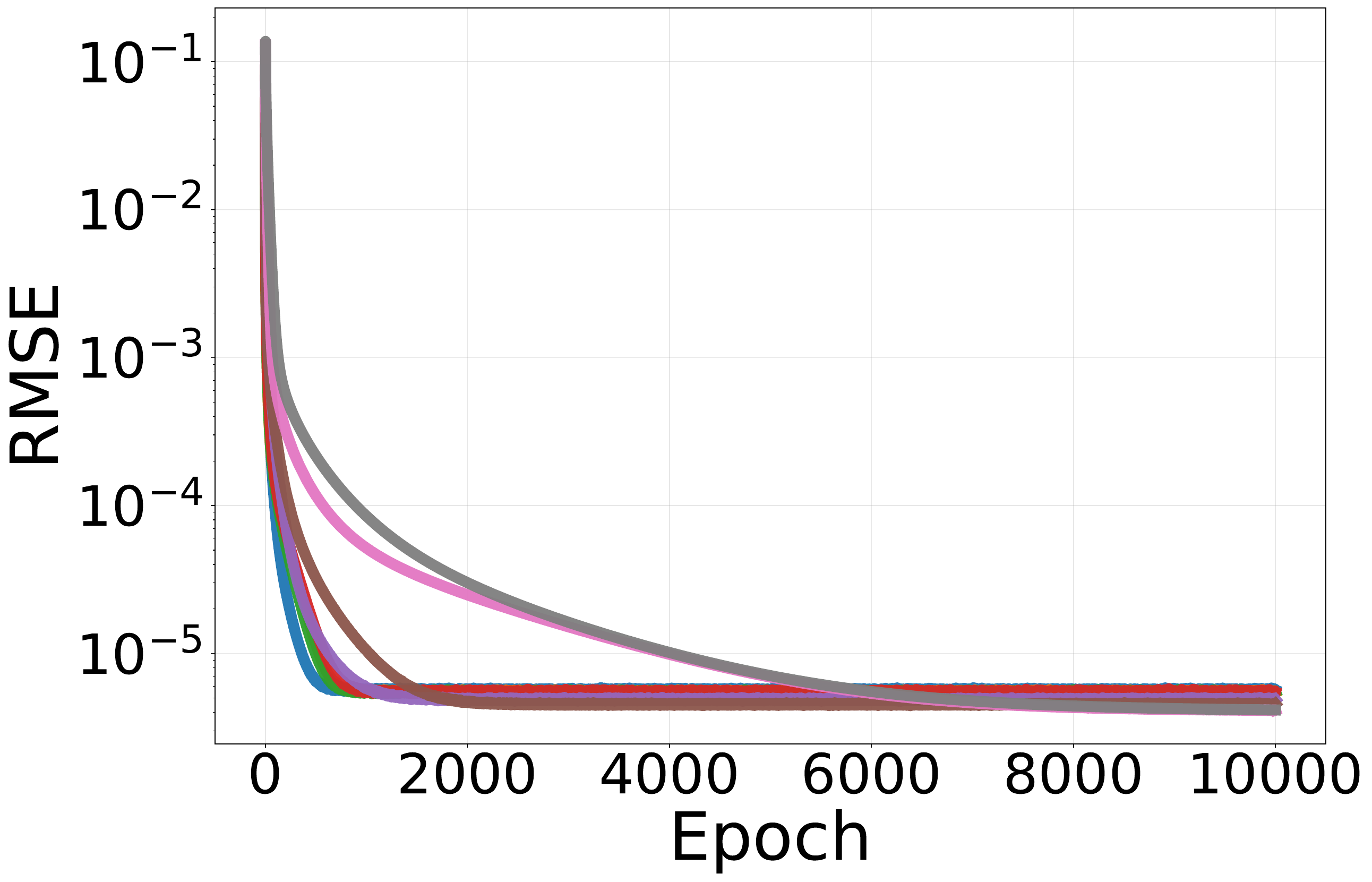}
        \caption{Batch Size - Adagrad}
        \label{fig:batch_size_adagrad}
    \end{subfigure}

    \caption{
        Learning rate and batch size experiments. RMSE plots over 10,000 epochs when training \mfann{} on the Sinc dataset. All models were trained with degree 3, and control points of (50x50).
        \textbf{(a)}: Various learning rates using Adagrad.
        \textbf{(b)}: Various batch sizes using SGD. 
        \textbf{(c)}: Various batch sizes using Adagrad. 
    }
    \label{fig:hyperparameters}
\end{figure*}\fi

\subsection{Model Characteristics} 
\label{sec:model-characteristics}

We compare \mfann{} to modern INR models (SIREN, WIRE, FINR), and two MLP variants: 1) a standard MLP, and 2) Fourier MLP (F-MLP) \citep{tancik2020fourier}, an MLP with an additional projection to Fourier space as its first layer.
For these comparisons, we use \mfann{} models trained with Adagrad. 
We intentionally avoid per-dataset hyperparameter tuning to preserve each architecture's inductive biases: each model uses one configuration for all four functions (\autoref{tab:model-settings} in \autoref{appendixE}).
We observe in \autoref{tab:model-comparison} that the MLP underfits every function relative to \mfann{}, as does the F-MLP on all but Psinc3. The INR results are mixed: F-INR underfits each function (in 32 of its 44 runs, its training error was lowest within the first 50 epochs, so it did not train stably with this configuration), WIRE has the lowest error on Psinc1, and SIREN has the lowest error on Psinc2 and Psinc3. \mfann{} has the lowest error on Sinc, the third-lowest on Psinc1 and Psinc2, and its largest gap on Psinc3, which mixes high- and low-frequency signals. Of all the models, \mfann{} has the most consistency in training, shown by its low coefficient of variation between runs, as expected for a model that is linear in its parameters and therefore has a convex training objective.

\begin{table*}[htb]
    \caption{RMSE on each function's training grid: mean and coefficient of variation (CV) over 11 runs. All models were trained for 10,000 epochs with a batch size of 128, and the learning rate was divided by 10 after 10 epochs without improvement. \mfann{} (90$\times$90 control points, degree 2) used Adagrad with a learning rate of 0.1; the baselines used Adam with a learning rate of 0.01 (architectures in \autoref{tab:model-settings}). Bold marks the lowest mean and CV in each row.}
    \label{tab:model-comparison}
    \footnotesize
    \setlength{\tabcolsep}{2pt}
    \centering
    
    \begin{tabular}{ccccccccccccc}
        \toprule
        &\multicolumn{2}{c}{\mfann{}}
        &\multicolumn{2}{c}{MLP} 
        &\multicolumn{2}{c}{F-MLP} 
        &\multicolumn{2}{c}{SIREN} 
        &\multicolumn{2}{c}{WIRE} 
        &\multicolumn{2}{c}{F-INR}\\
        Function & Mean & CV & Mean & CV & Mean & CV & Mean & CV & Mean & CV & Mean & CV\\
        \midrule
        Sinc  & 
        $\boldsymbol{1.08\mathrm{e}^{-7}}$ &
        $\boldsymbol{0.0361}$ &
        $2.86\mathrm{e}^{-2}$ &
        $1.52$ &
        $3.18\mathrm{e}^{-4}$ &
        $1.97$ &
        $6.85\mathrm{e}^{-6}$ &
        $1.91$ &
        $2.53\mathrm{e}^{-4}$ &
        $0.47$ &
        $5.00\mathrm{e}^{-2}$ &
        $0.66$ 
        \\
        Psinc1  & 
        $7.44\mathrm{e}^{-3}$ &
        $\boldsymbol{0.0008}$ &
        $3.73\mathrm{e}^{-2}$ &
        $0.73$ &
        $1.65\mathrm{e}^{-2}$ &
        $0.63$ &
        $4.09\mathrm{e}^{-4}$ &
        $1.78$ &
        $\boldsymbol{3.19\mathrm{e}^{-4}}$ &
        $0.58$ &
        $8.53\mathrm{e}^{-2}$ &
        $0.26$ 
        \\
        Psinc2  & 
        $8.47\mathrm{e}^{-3}$ &
        $\boldsymbol{0.0008}$ &
        $6.01\mathrm{e}^{-2}$ &
        $0.64$ &
        $5.46\mathrm{e}^{-2}$ &
        $0.78$ &
        $\boldsymbol{1.86\mathrm{e}^{-4}}$ &
        $1.58$ &
        $1.01\mathrm{e}^{-3}$ &
        $1.67$ &
        $8.86\mathrm{e}^{-2}$ &
        $0.18$ 
        \\
        Psinc3  & 
        $6.17\mathrm{e}^{-3}$ &
        $\boldsymbol{0.0024}$ &
        $2.70\mathrm{e}^{-2}$ &
        $0.76$ &
        $1.18\mathrm{e}^{-3}$ &
        $0.59$ &
        $\boldsymbol{9.01\mathrm{e}^{-6}}$ &
        $2.17$ &
        $5.91\mathrm{e}^{-4}$ &
        $0.45$ &
        $6.90\mathrm{e}^{-2}$ &
        $0.57$ 
        \\
        \bottomrule
    \end{tabular}
\end{table*}

\ifneurips\else\begin{table*}[htb]
\byvenue{}{\centering}
\begin{minipage}{\byvenue{0.37}{0.36}\linewidth}
    \centering
    \includegraphics[width=1\linewidth]{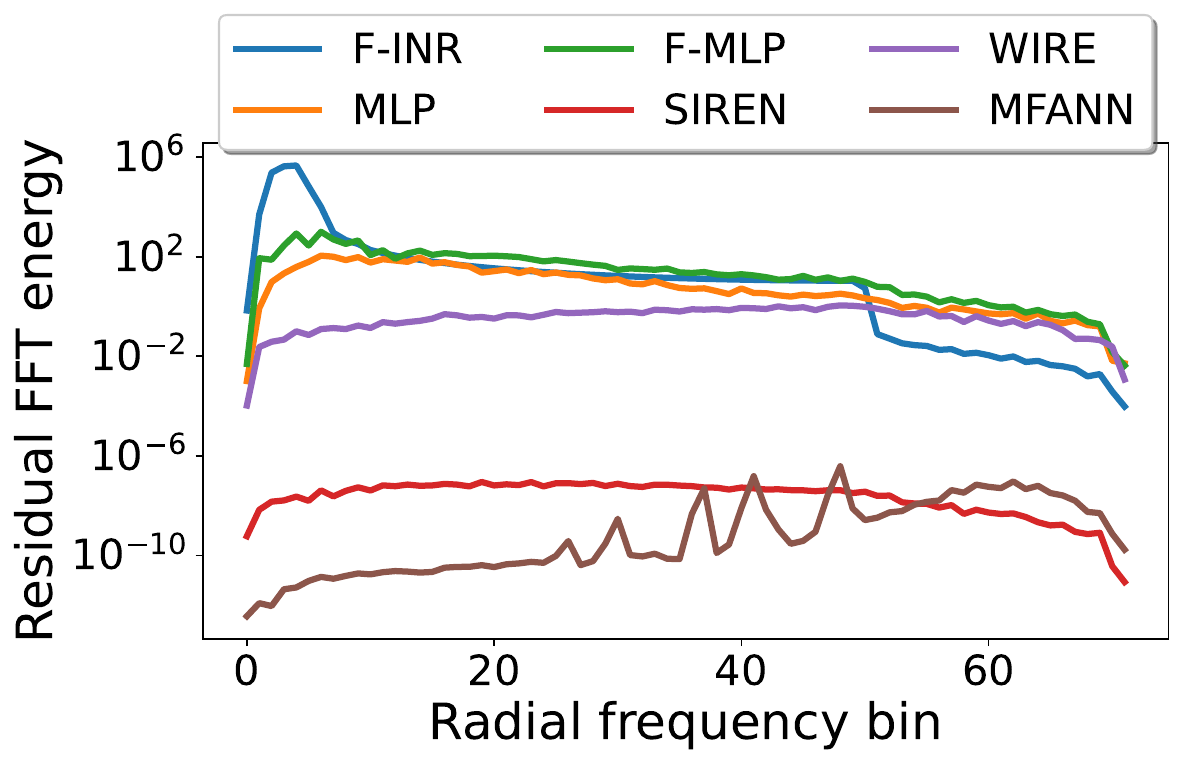}
    \captionof{figure}{The residual energy in frequency bins of each model's prediction. The plot shows the improved low-frequency fit of \mfann{} and decreased accuracy at high frequencies.}
    \label{fig:spectral-bias}
\end{minipage}
\byvenue{\hfill}{\hspace{0.5cm}}
\begin{minipage}{\byvenue{0.6}{0.56}\linewidth}
    \caption{Statistics of the Neural Tangent Kernel at initialization on the Sinc training grid: mean and coefficient of variation (CV) over 10 initializations. Rank counts the nonzero eigenvalues %
    , and $\kappa$ is the ratio of the largest to the smallest of them. $>$ marks a lower bound, used where the smallest eigenvalues are too small for float64 to resolve. The decay ratio is the mean of the top 10 eigenvalues over the mean of eigenvalues 11 to 100, and top-10 energy is the share of the trace in the top 10 eigenvalues. \mfann{} has 50$\times$50 cubic control points and is shown without its redundant output bias, which adds a single constant mode ($\lambda_1 \approx 10^4$); the MLPs have two hidden layers of 500 units. %
    }
    \label{tab:ntk-table}
    \footnotesize
    \setlength{\tabcolsep}{1pt}
    \centering
    \resizebox{\ifdim\width>\linewidth\linewidth\else\width\fi}{!}{%
    \begin{tabular}{l c cc cc cc cc}
        \toprule
        & Rank
        & \multicolumn{2}{c}{$\kappa$}
        & \multicolumn{2}{c}{$\lambda_1/\lambda_{50}$}
        & \multicolumn{2}{c}{Decay Ratio}
        & \multicolumn{2}{c}{Top-10 Energy} \\
        \cmidrule(lr){3-4} \cmidrule(lr){5-6} \cmidrule(lr){7-8} \cmidrule(lr){9-10}
        Model & (of $10^4$) & Mean & CV & Mean & CV & Mean & CV & Mean & CV \\
        \midrule
        \mfann{} & 2500   & $4.75e^{2}$  & $0$         & $1.11e^{0}$  & $0$         & $1.11e^{0}$  & $0$         & $1.84e^{-2}$ & $0$ \\
        MLP                & 9990   & $7.03e^{16}$ & $1.5e^{0}$  & $5.42e^{3}$  & $9.2e^{-2}$ & $4.14e^{2}$  & $6.4e^{-2}$ & $9.75e^{-1}$ & $1.6e^{-3}$ \\
        F-MLP              & $10^4$ & $2.76e^{5}$  & $8.5e^{-2}$ & $1.18e^{2}$  & $2.9e^{-2}$ & $1.38e^{1}$  & $2.6e^{-2}$ & $4.29e^{-1}$ & $1.9e^{-2}$ \\
        SIREN              & 6352   & $>4.5e^{21}$ & --          & $4.62e^{0}$  & $6.0e^{-2}$ & $3.44e^{0}$  & $2.7e^{-2}$ & $2.61e^{-1}$ & $2.1e^{-2}$ \\
        WIRE               & $10^4$ & $3.29e^{2}$  & $1.5e^{-1}$ & $1.27e^{0}$  & $1.4e^{-1}$ & $1.17e^{0}$  & $1.7e^{-2}$ & $2.21e^{-2}$ & $1.7e^{-2}$ \\
        F-INR              & 56     & $>1.9e^{20}$ & --          & $2.86e^{19}$ & $2.9e^{-1}$ & $>1.6e^{10}$ & --          & $1.00e^{0}$  & $7.6e^{-11}$ \\
        \bottomrule
    \end{tabular}}
\end{minipage}
\end{table*}
\fi

\subsubsection{Inductive Bias} 
\label{sec:inductive-bias}
We examine both the spectral bias and the neural tangent kernel (NTK) \citep{jacot2018ntk,novak2022fastntk} of each model on the Sinc dataset to characterize the inductive bias of \mfann{}. 

\textbf{Spectral Bias:}
One explanation for the underfitting of the baseline MLP models is that neural networks have a spectral bias in functional approximation. They fit the low-frequency data first, often missing the higher-frequency signal in the data \citep{tancik2020fourier}. 
For the Sinc function, the MLP, F-MLP and F-INR leave large residuals even at low frequencies (see Figure~\ref{fig:spectral-bias}). 
\mfann{} has the smallest residual at low and intermediate frequencies; at the highest frequencies, SIREN's residual is comparable. 
In \autoref{tab:model-comparison}, \mfann{} fits the high-frequency Psinc1 and Psinc2 two to six times better than the F-MLP and Sinc more than three orders of magnitude better, but falls behind the F-MLP when the signal mixes high and low frequencies (Psinc3). %

\textbf{Neural Tangent Kernels:}

To further characterize \mfann{}'s inductive bias, we compute the empirical NTK of each model at initialization on the Sinc training grid (\autoref{tab:ntk-table}). Because \mfann{} is linear in its parameters, its NTK, $BB^\top$ for the B-spline basis $B$ evaluated at the grid points (plus a constant from the output bias), does not depend on the initialization (CV of 0), does not change during training, and has rank equal to the number of control points. 
Without the redundant bias, \mfann{} has the flattest leading spectrum of any model ($\lambda_1/\lambda_{50} = 1.11$, $\kappa = 475$), and its kernel is exactly zero for 98\% of point pairs. In contrast, the MLP concentrates 97.5\% of its kernel energy in its top 10 eigenvalues (43\% with Fourier features), SIREN and F-INR are ill-conditioned beyond float64 resolution ($\kappa > 10^{20}$), and WIRE's spectrum is comparably flat but full rank. These results support the interpretation that \mfann{}'s compactly supported, well-conditioned B-spline basis functions encode locality and mitigate spectral bias up to the resolution set by the control points, yielding a kernel structure fundamentally distinct from alternative INR models.

\ifneurips\fi

\subsubsection{Catastrophic Forgetting}
\label{sec:forgetting}
When fitting a neural network for functional approximation, a key problem arises %
during backpropagation, where weight updates may affect points in the domain that are outside of the batch. We draw parallels between this behavior and catastrophic forgetting \citep{kirkpatrick2017overcoming, mccloskey1989catastrophic}. A model, if well fit to a subsection of the domain, should not drift from that fit if the subdomain does not reappear in training. 
To explore model drift, we use a two-stage process. 
First, each model is trained on Sinc for 10,000 epochs (one run from \autoref{tab:model-comparison}). 
Then, we remove a quarter of the domain from the training set, in three scenarios: 1) a contiguous quadrant; 2) tiles over the domain; and 3) a uniform random sample of points. 
Starting from the best checkpoint, we train each model for 200 more epochs with its original optimizer and learning rate, with the optimizer state reset, and track how its prediction on the removed points changes.

\begin{figure*}[htb]
    \byvenue{\raggedright}{\centering}
    \begin{subfigure}[t]{0.65\linewidth}
        \centering
        \includegraphics[width=1\linewidth]{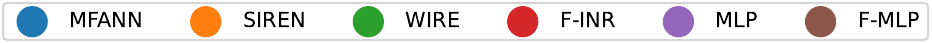}
    \end{subfigure}

    \vspace{0.1em}

    \begin{subfigure}[t]{\byvenue{0.28}{0.25}\linewidth}
        \centering
        \includegraphics[width=\linewidth]{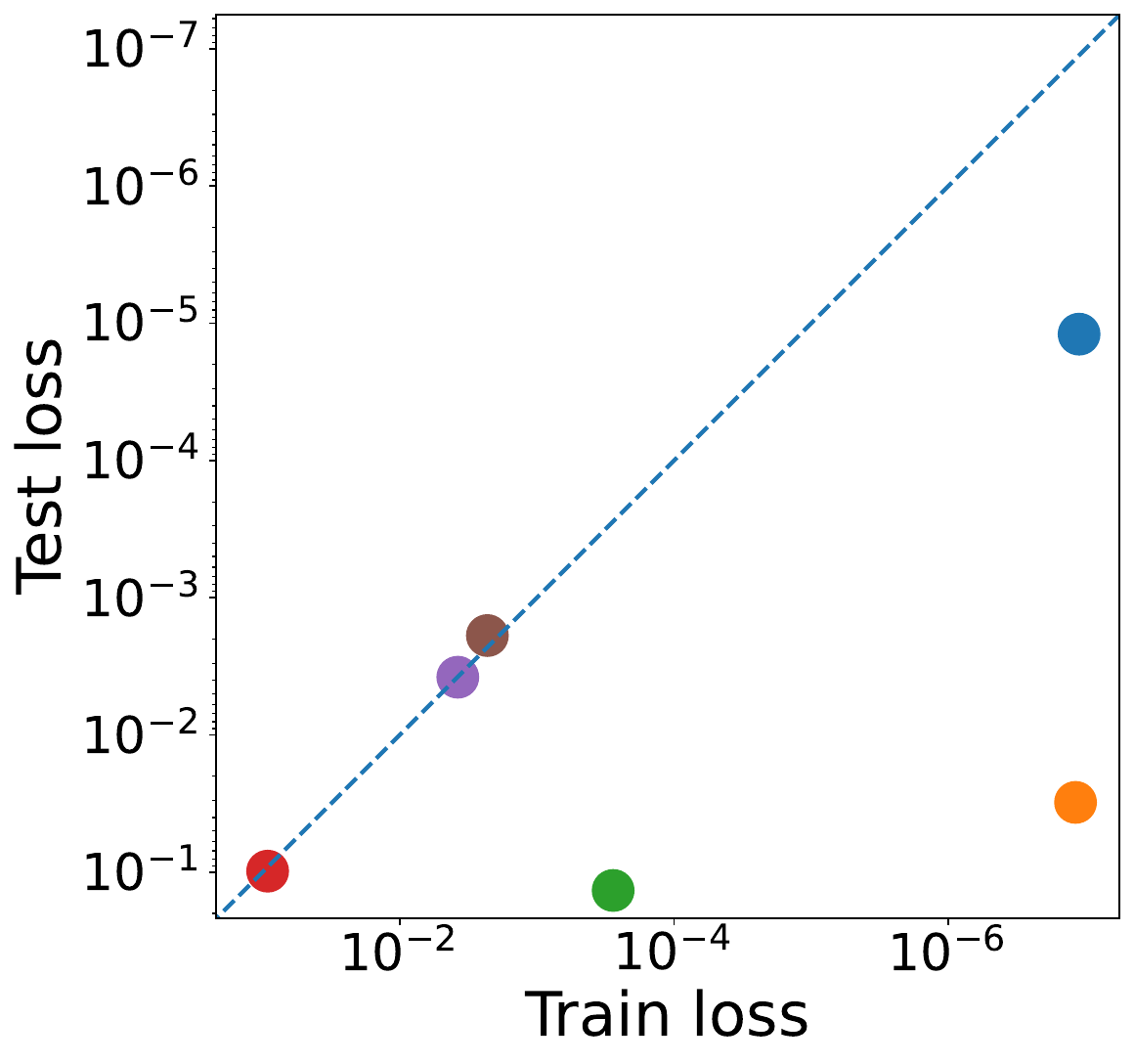}
        \caption{Overfitting}
        \label{fig:overfitting}
    \end{subfigure}
    \byvenue{\hfill}{}
    \begin{subfigure}[t]{\byvenue{0.35}{0.32}\linewidth}
        \centering
        \includegraphics[width=\linewidth]{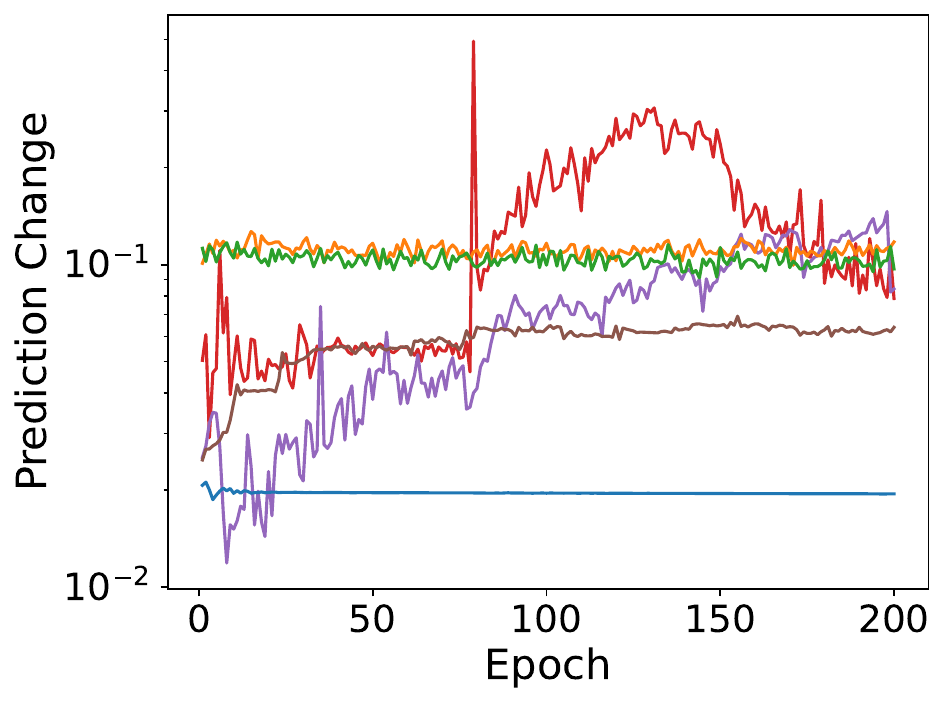}
        \caption{Forgetting}
        \label{fig:forgetting}
    \end{subfigure}
    \begin{subfigure}[t]{\byvenue{0.35}{0.32}\linewidth}
        \centering
        \includegraphics[width=\linewidth]{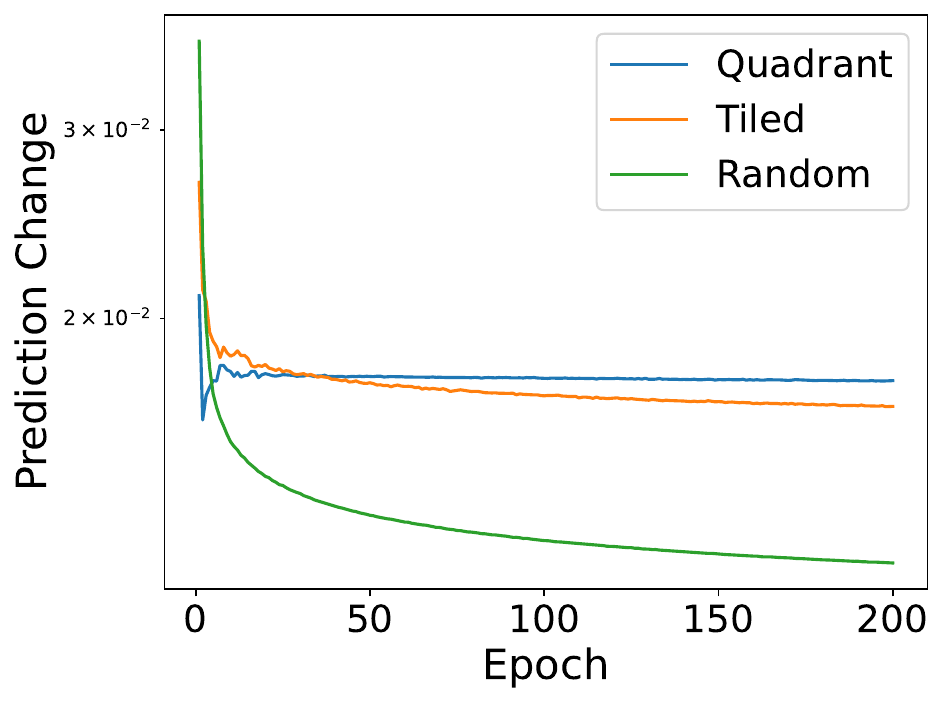}
        \caption{Forgetting by Region}
        \label{fig:forgetting-region}
    \end{subfigure}

    \caption{
        Overfitting and forgetting experiments. 
        \textbf{(a)}~Overfitting plot comparing train RMSE to test RMSE for one model of each type fit to the Sinc dataset (both axes are inverted, so lower error is up and to the right). Models are trained for 10,000 epochs on a 100x100 grid. The best checkpoint is evaluated at a resolution of 1000x1000 to report test RMSE.
        \textbf{(b)}~Mean absolute change in each model's prediction on the top-left quadrant, which was removed from the training set before fine-tuning, relative to its prediction before fine-tuning. 
        \textbf{(c)}~The same quantity for \mfann{} when the removed quarter is a quadrant, a set of tiles, or a random sample of points. 
    }
    \label{fig:overfitting-forgetting}
\end{figure*}

\autoref{fig:forgetting} shows the mean absolute change in each model's prediction on the dropped top-left quadrant, relative to its prediction before fine-tuning. 
Resetting the optimizer makes the first updates large for every model (after one epoch, the error on the dropped quadrant rises from about $10^{-7}$ to $2\times10^{-2}$ for \mfann{} and to $0.15$ for SIREN), so what matters is how the change evolves afterwards. 
After the first few epochs, \mfann{} has the smallest change, and its prediction on the dropped region then stays fixed, whereas the MLP and F-MLP keep drifting away from their earlier fit, SIREN and WIRE change by about $10^{-1}$ throughout, and F-INR fluctuates strongly. 
This follows from the finite support of the B-splines: a control point whose basis function lies entirely inside the dropped quadrant receives no gradient, so only the band near the quadrant's boundary can move. 
\autoref{fig:forgetting-region} compares the three drop patterns for \mfann{}. The contiguous quadrant changes least at first and then stays flat. With random drops, every basis function keeps some training points, so the first update moves the whole region, but the model then returns toward its earlier fit and ends with the smallest change.

\subsubsection{Overfitting}
\label{sec:overfitting}

Finally, in \autoref{fig:overfitting},
we show that \mfann{} models are less prone to overfitting than other INR methods. 
We evaluate one Sinc model of each type on a 1000$\times$1000 grid of the same function, which measures how well each model interpolates between its training points. 
\mfann{} matches SIREN's training error ($1.1\times10^{-7}$ and $1.2\times10^{-7}$), but its test error is more than three orders of magnitude lower ($1.2\times10^{-5}$ vs.\ $3.1\times10^{-2}$). WIRE also tests far worse than it trains, while the MLP, F-MLP and F-INR do not overfit but have much higher training error. 
We attribute this to the B-spline basis: between grid points, \mfann{} is a piecewise polynomial that cannot oscillate on scales finer than its knot spacing, whereas the sinusoidal and wavelet activations of SIREN and WIRE can fit the grid with components that oscillate between samples.

\ifneurips\else\newcommand{\cesmmapcaption}{Map of errors from \mfann{} model trained on CESM with 1200$\times$2400 control points.}
\newcommand{\cesmtablecaption}{RMSE of \mfann{} and MFA on the CESM dataset for increasing numbers of control points (degree 3). \mfann{} was trained with Adagrad (learning rate 0.1, batch size 512) under a 12-hour limit, which stopped the runs after 340 to 572 of their 5,000 epochs.}
\newcommand{\cesmtabular}{%
\begin{tabular}{ccc}
    \toprule
    \# Control Points & \mfann{} & MFA \\
    \midrule
    150 $\times$ 300    &   $2.99\mathrm{e}^{-3}$     &   $2.90\mathrm{e}^{-3}$      \\
    300 $\times$ 600    &   $1.04\mathrm{e}^{-3}$     &   $9.88\mathrm{e}^{-4}$       \\
    600 $\times$ 1200   &   $4.24\mathrm{e}^{-4}$     &   $3.64\mathrm{e}^{-4}$        \\
    1200 $\times$ 2400  &   $1.72\mathrm{e}^{-4}$     &   $1.24\mathrm{e}^{-4}$       \\
    \bottomrule
\end{tabular}}

\ifneurips
\begin{table}[htb]
\begin{minipage}{0.56\linewidth}
\centering
\includegraphics[width=1\linewidth]{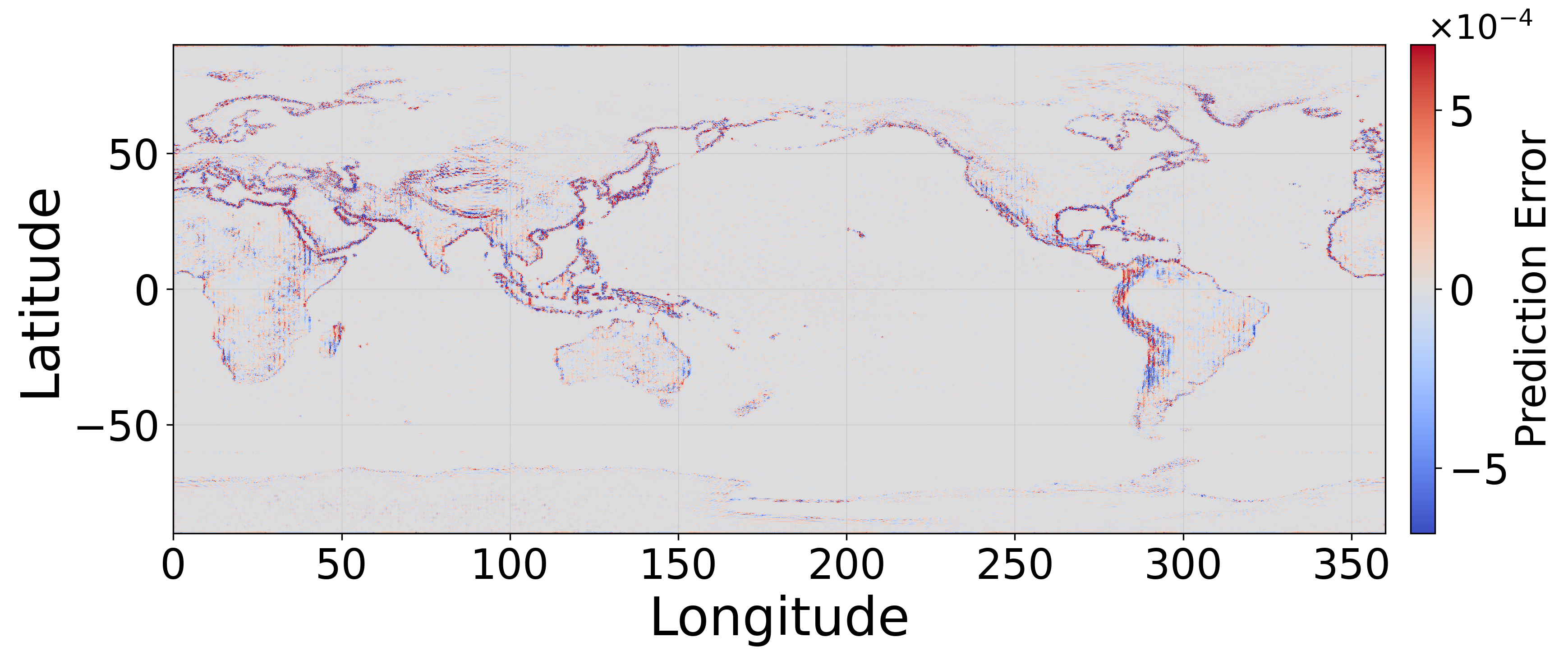}
\captionof{figure}{\cesmmapcaption}
\label{fig:cesm-map}
\end{minipage}
\hfill
\begin{minipage}{0.4\linewidth}
\centering
\footnotesize
\setlength{\tabcolsep}{3pt}
\caption{\cesmtablecaption}
\label{tab:cesm-table}
\cesmtabular
\end{minipage}
\end{table}
\else
\begin{figure}[htb]
\includegraphics[width=1\linewidth]{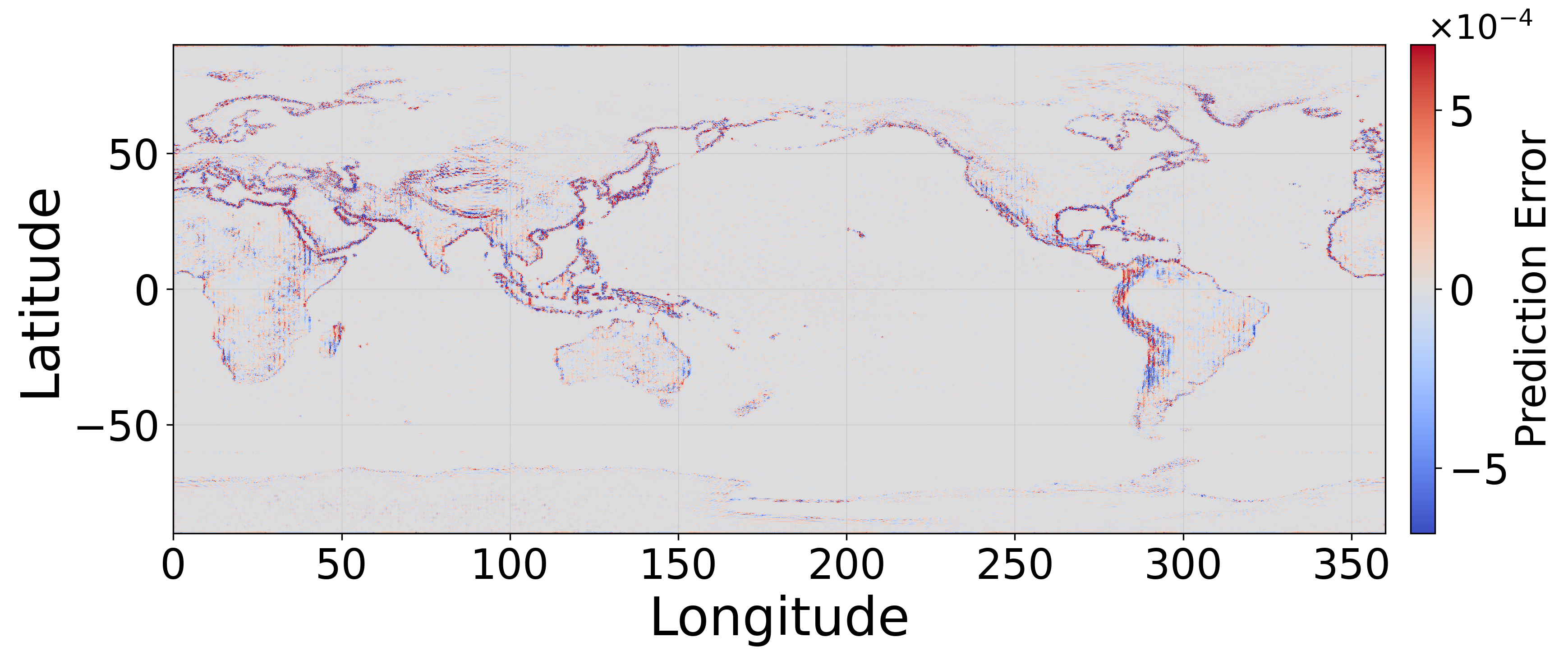}
\captionof{figure}{\cesmmapcaption}
\label{fig:cesm-map}
\end{figure}
\begin{table}[htb]
\footnotesize
\setlength{\tabcolsep}{3pt}
\caption{\cesmtablecaption}
\label{tab:cesm-table}
\centering
\cesmtabular
\end{table}
\fi
\fi

\subsection{Applications}

A primary MFA use case is modeling scientific data. 
To evaluate \mfann{}'s ability to model real-world scientific data, we use the Community Atmosphere Model (CAM) developed at the National Center for Atmospheric Research as a part of the Community Earth System Model (CESM) \citep{neale2010camdescription}. The dataset is a 1800~$\times$~3600 2-d domain. Specifically, we model the FLDSC (clearsky downwelling longwave flux at surface) variable at each grid point. 
In \autoref{tab:cesm-table} we show the RMSE of \mfann{} models at increasing numbers of control points. Even though the runs stopped early, \mfann{} comes within 40\% of the directly solved MFA (3\% at the coarsest resolution). We show the errors of the highest resolution \mfann{} in Figure~\ref{fig:cesm-map}. We see larger errors at the coastlines, as expected, since clear-sky downwelling longwave flux at the surface (FLDSC) is highly sensitive to surface type (e.g. ocean vs. land).

\ifneurips\newcommand{\cesmmapcaption}{Map of errors from \mfann{} model trained on CESM with 1200$\times$2400 control points.}
\newcommand{\cesmtablecaption}{RMSE of \mfann{} and MFA on the CESM dataset for increasing numbers of control points (degree 3). \mfann{} was trained with Adagrad (learning rate 0.1, batch size 512) under a 12-hour limit, which stopped the runs after 340 to 572 of their 5,000 epochs.}
\newcommand{\cesmtabular}{%
\begin{tabular}{ccc}
    \toprule
    \# Control Points & \mfann{} & MFA \\
    \midrule
    150 $\times$ 300    &   $2.99\mathrm{e}^{-3}$     &   $2.90\mathrm{e}^{-3}$      \\
    300 $\times$ 600    &   $1.04\mathrm{e}^{-3}$     &   $9.88\mathrm{e}^{-4}$       \\
    600 $\times$ 1200   &   $4.24\mathrm{e}^{-4}$     &   $3.64\mathrm{e}^{-4}$        \\
    1200 $\times$ 2400  &   $1.72\mathrm{e}^{-4}$     &   $1.24\mathrm{e}^{-4}$       \\
    \bottomrule
\end{tabular}}

\ifneurips
\begin{table}[htb]
\begin{minipage}{0.56\linewidth}
\centering
\includegraphics[width=1\linewidth]{figures/graphics/map.png}
\captionof{figure}{\cesmmapcaption}
\label{fig:cesm-map}
\end{minipage}
\hfill
\begin{minipage}{0.4\linewidth}
\centering
\footnotesize
\setlength{\tabcolsep}{3pt}
\caption{\cesmtablecaption}
\label{tab:cesm-table}
\cesmtabular
\end{minipage}
\end{table}
\else
\begin{figure}[htb]
\includegraphics[width=1\linewidth]{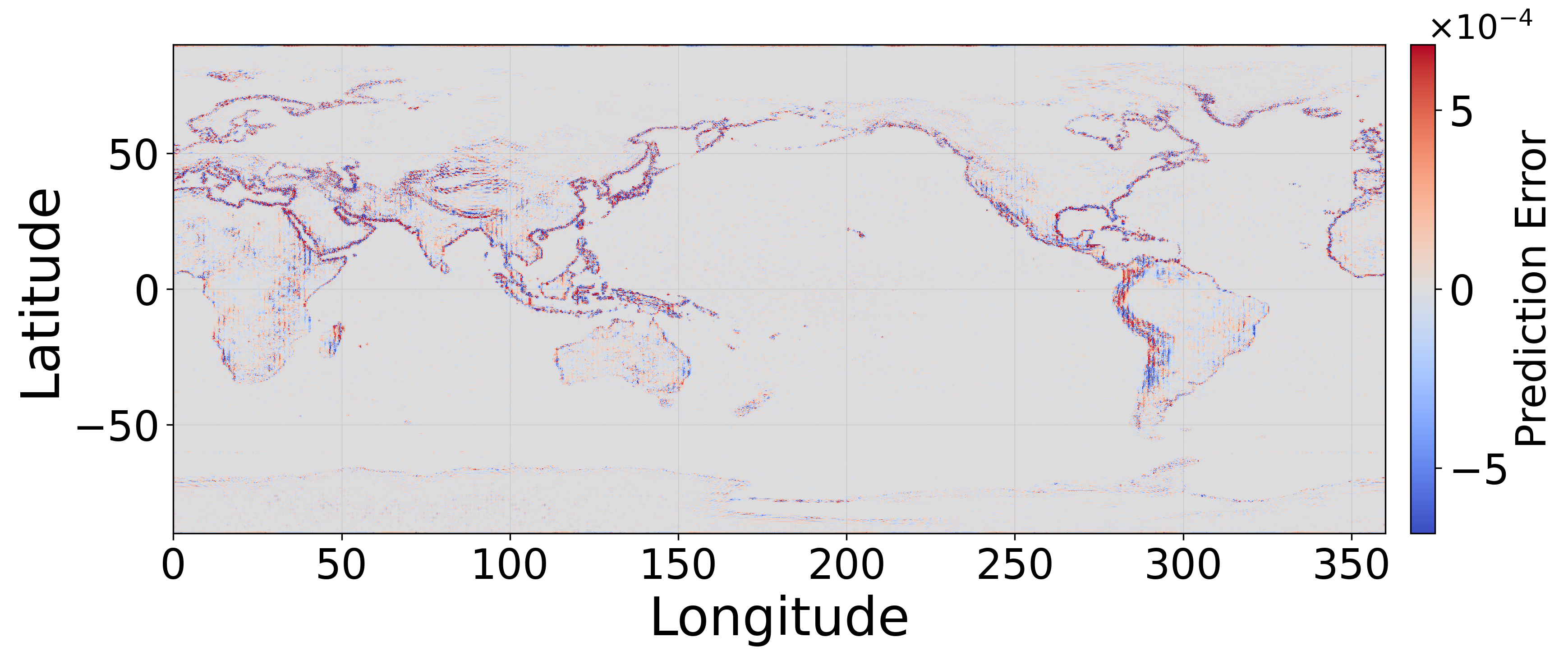}
\captionof{figure}{\cesmmapcaption}
\label{fig:cesm-map}
\end{figure}
\begin{table}[htb]
\footnotesize
\setlength{\tabcolsep}{3pt}
\caption{\cesmtablecaption}
\label{tab:cesm-table}
\centering
\cesmtabular
\end{table}
\fi
\fi

\section{Conclusion}

We have introduced Multivariate Functional Approximation Neural Networks (\mfann{}), a new data modeling paradigm for multivariate functional approximation that represents the traditional MFA method as a neural network. This representation allows us to fit MFA using stochastic gradient-based methods. We showed that \mfann{}s have unique spectral bias while being less prone to overfitting and to forgetting than other INRs. While iterative optimization of \mfann{} models takes longer than solving an MFA, \mfann{} models show promise for modeling streaming datasets in online learning settings. The sparsity of \mfann{} models offers an alternative to neural network layer construction and warrants further research.

\clearpage
\ifneurips\else
\onecolumn
\fi

\ifdraft
\nocite{*}
\fi

\clearpage 
\bibliography{references/clean}

\clearpage 

\ifneurips\else
\clearpage
\fi

\appendix

\appendix
\onecolumn

\section{Optimizer Choice}
\label{appendixA}

Below, we train \mfann{} models with a variety of optimizers across our analytical datasets to understand how the choice of optimizer affects the training behavior of \mfann{}. 

We run our experiments over eight optimizers. We selected optimizers with per-parameter adaptive rates (Adadelta~\citep{zeiler2012adadelta}, Adagrad~\citep{duchi2011adaptive}), with first- and second-moment adaptivity (Adam~\citep{Kingma2014AdamAM}, AdamW, NAdam, RAdam, Adamax), and standard SGD. 

\begin{table}[hbt]
    \centering
    \caption{Learning rates per optimizer used during the optimizer choice experiments.}
    \label{tab:optimizer-choice-learning-rate}
    \begin{tabular}{cc}
        \toprule
        Optimizer & Learning Rate \\
        \midrule
        Adadelta  & 1.0    \\ 
        Adagrad  &   0.1  \\
        Adam  &  0.001 \\
        AdamW  &   0.001  \\
        NAdam  & 0.002      \\
        RAdam  & 0.001   \\
        Adamax  & 0.002      \\
        SGD  & 0.1   \\
        \bottomrule
    \end{tabular}
\end{table}

In these experiments, we used PyTorch's default learning rate for each optimizer, except for Adagrad and SGD, for which we used 0.1 (see \autoref{tab:optimizer-choice-learning-rate}). 

For the Sinc dataset, we find that the Adagrad optimizer converges to the lowest root-mean-square error (RMSE). We also see SGD and Adadelta are the slowest to converge, and achieve the highest final RMSE. The other optimizers converge quickly but are underfit compared with Adagrad (see \autoref{fig:rmse_by_optimizer_combined}).

In Polysinc 1, we see that SGD converges slowly and underfits after 5000 epochs when compared with the other optimizers. All of the other optimizers tested converge to similar errors, with Adagrad converging the fastest. We see similar behavior across the other Polysinc datasets. 

In the paper, we run experiments with both Adagrad and SGD to represent the different optimizer dynamics seen in this analysis. 

\begin{figure*}[t]
\centering
\setlength{\tabcolsep}{2pt} %
\renewcommand{\arraystretch}{2} %
\begin{tabular}{cc}
\subcaptionbox{Sinc\label{subfig:optimizer_sinc}}{\includegraphics[width=0.48\textwidth]{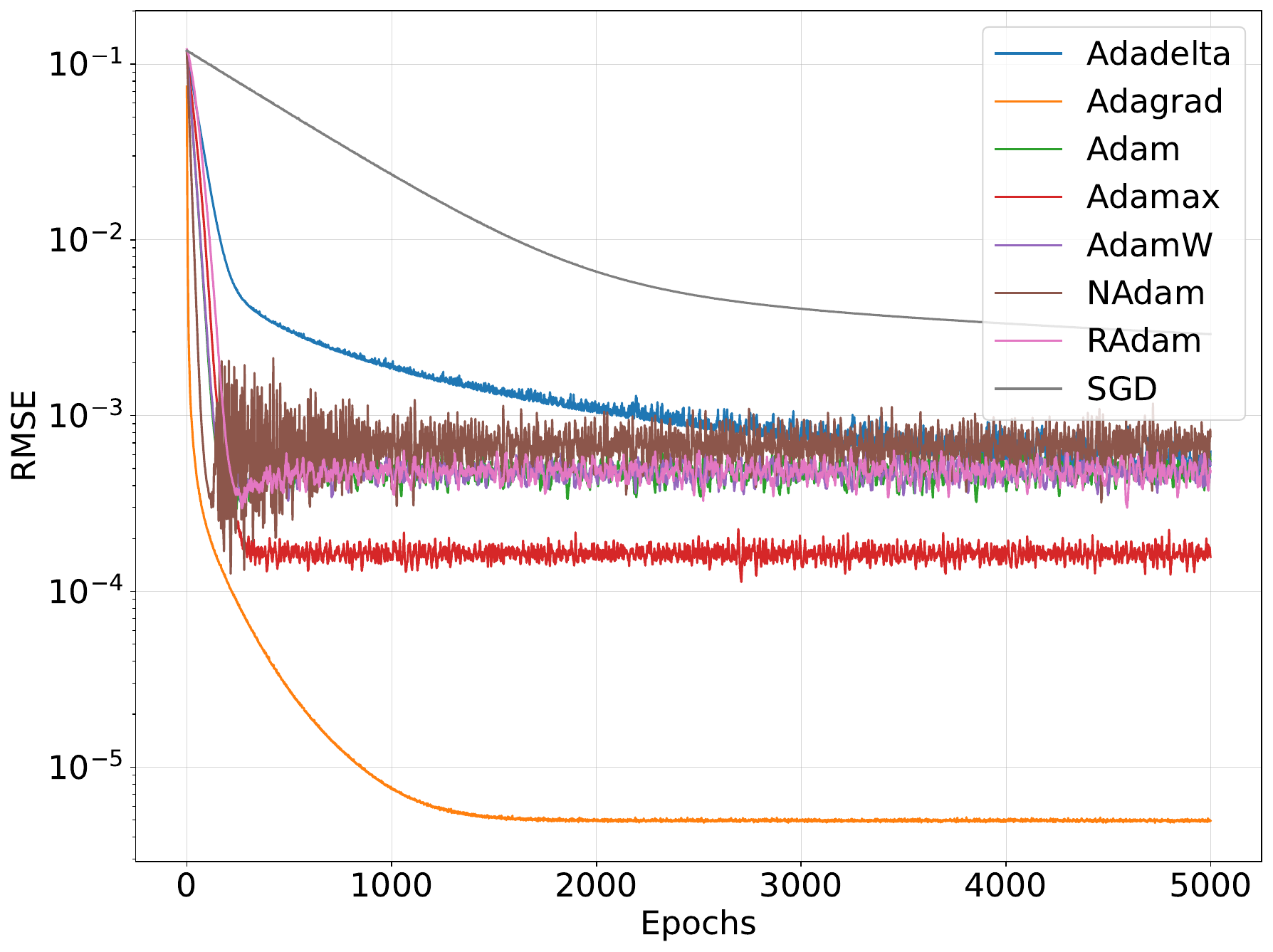}} &
\subcaptionbox{PSinc 1\label{subfig:optimizer_psinc1}}{\includegraphics[width=0.48\textwidth]{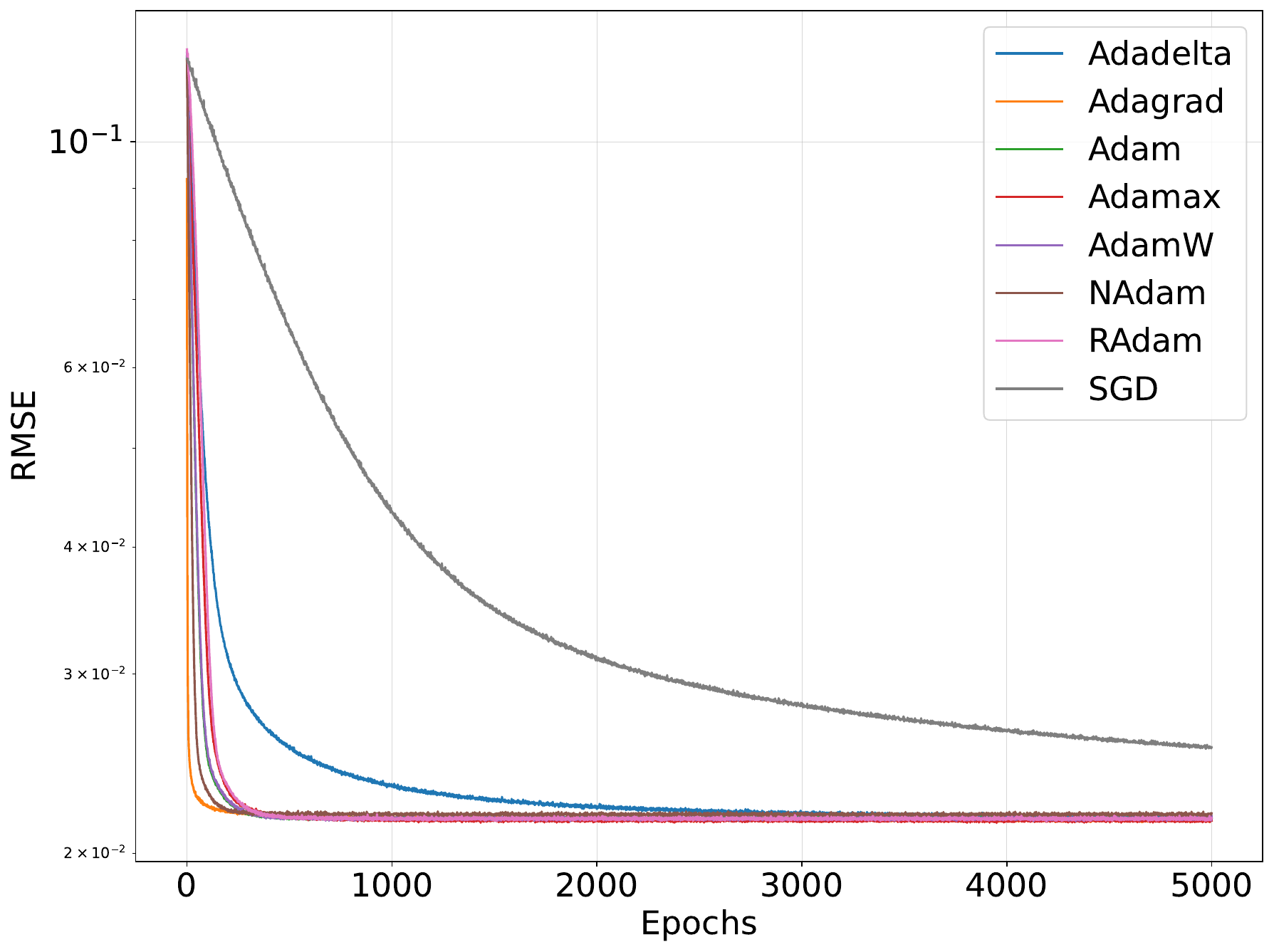}} \\
\subcaptionbox{PSinc 2\label{subfig:optimizer_psinc2}}{\includegraphics[width=0.48\textwidth]{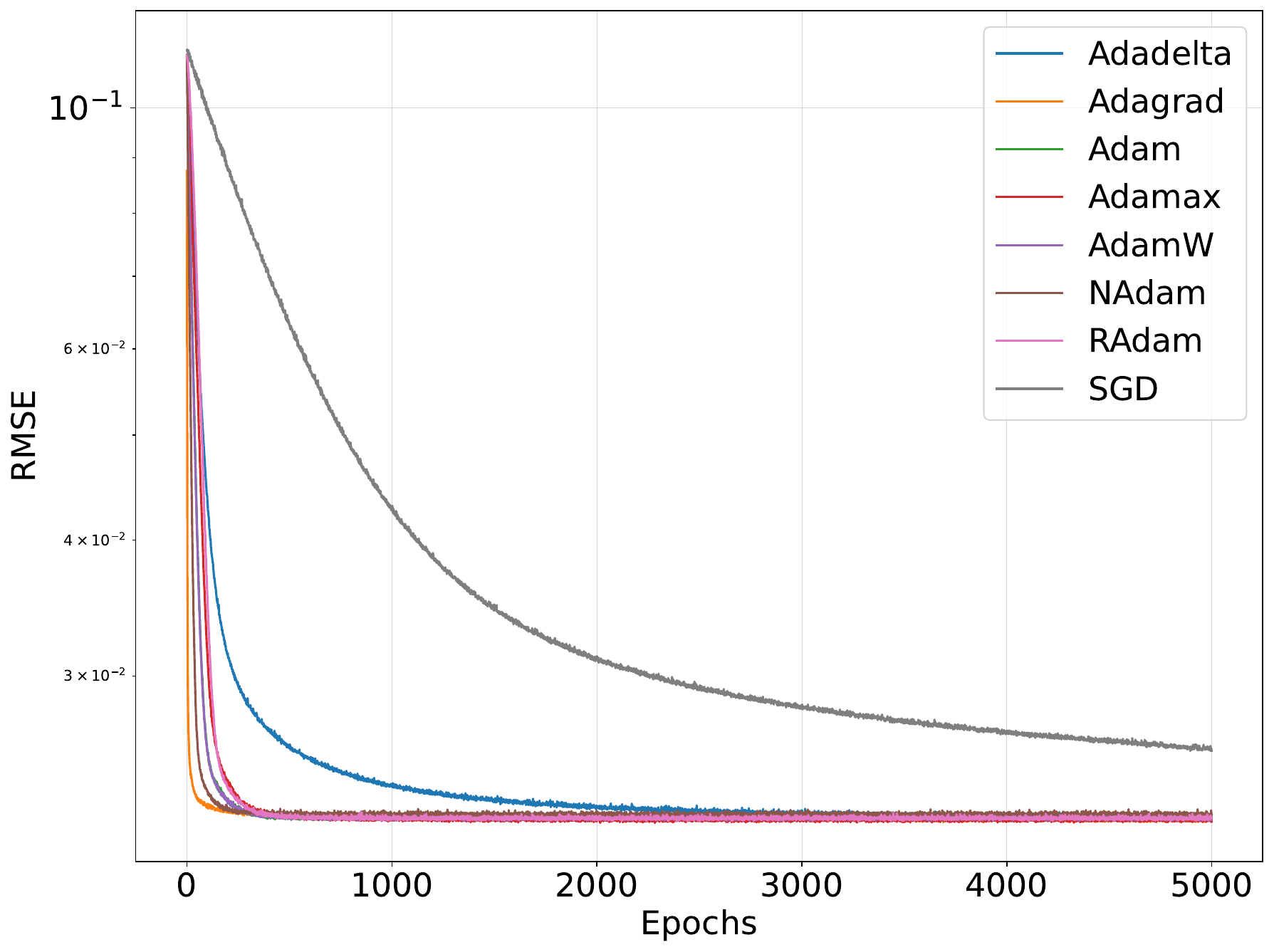}} &
\subcaptionbox{PSinc 3\label{subfig:optimizer_psinc3}}{\includegraphics[width=0.48\textwidth]{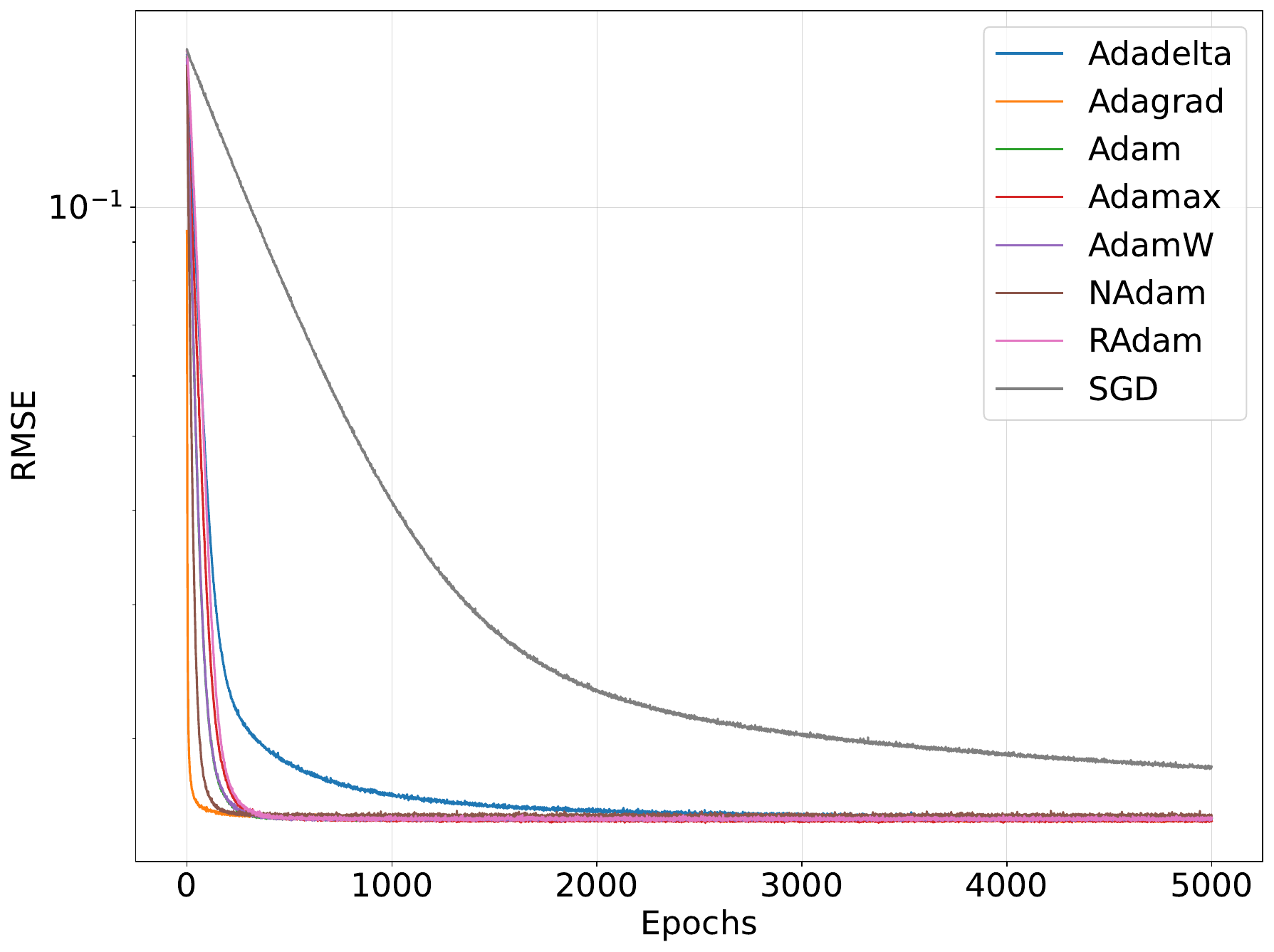}} \\
\end{tabular}
\caption{
    RMSE for each epoch during training of various optimizers for each of the analytical datasets. We use standard learning rates from the literature.
}
\label{fig:rmse_by_optimizer_combined}
\end{figure*}

\clearpage

\section{Caching Strategies}
\label{appendixB}

Below, we highlight the differences in caching strategies of \mfann{}. We provide pseudocode for all three of the dense caching methods: dim-cache, outer-cache, and layer-cache. The sparse caching method is a simple transformation of a layer cache to a sparse matrix.  

In \autoref{alg:build-dimension-cache}, we provide the pseudocode for building an \mfann{} cache per dimension of the dataset. To evaluate \mfann{} using this cache, for each entry in the batch, we loop through each dimension and get the cached values before taking an outer product. In our experiments, we use \textit{apply\_along\_axis} to parallelize this evaluation across the batch.

In \autoref{alg:build-outer-cache}, we show how we can build a cache of the outer products from this dimensional cache. Saving the outer cache removes the repeated outer product calculation from the forward pass of \mfann{}. The trade-offs are memory requirements to store the outer product (which increase with degree), and the need to support complex indexing operations in the forward pass to insert these outer products.

In \autoref{alg:build-layer-cache}, we show the pseudocode for the layer cache, which reduces the forward pass to a simple index lookup by storing the full dense projection to B-spline space for each grid point in a dataset's domain. The main trade-off for this method is the memory requirement, which scales with the number of grid points and the number of control points used to model the dataset. 

The layer cache is sparse, with only $((degree+1)^{d})$ elements in each layer being nonzero. We can mitigate the memory requirements by converting it to a sparse matrix. For each batch in training, we can look up the entry in this sparse matrix, and either convert it to a dense matrix before the forward pass or update our forward pass to use sparse matrix multiplication. 

\begin{figure*}[htb]
\caption{Pseudocode for building an \mfann{} cache per dimension.}
\label{alg:build-dimension-cache}
\begin{algorithmic}[1]
\Procedure{build\_dimension\_cache}{}
    \State $\textit{cache} \gets [\ ]$
    \For{$\textit{dim} \gets 0$ \textbf{to} $\textit{num\_dims}-1$}
        \State $\textit{spans} \gets \textit{spans}[\textit{dim}]$
        \State $\textit{degree} \gets \textit{degree}[\textit{dim}]$
        \State $\textit{funcs} \gets \textit{basis\_funcs}[\textit{dim}]$
        \State $\textit{dim\_cache} \gets \{\}$
        \State $\textit{idxs} \gets \textsc{Unique}\big(\textit{grid\_lines}[:, \textit{dim}]\big)$
        \For{\textbf{each} $\textit{idx} \in \textit{idxs}$}
            \State $\textit{coord} \gets \textit{get\_normalized\_coord(idx)})$
            \State $\textit{minspan} \gets \min\!\big(\textsc{BisectRight}(\textit{spans},\textit{coord}) - 1,\ |\textit{spans}| - 2\big)$
            \State $\textit{minspan} \gets \max(\textit{minspan}, 0)$
            \State $\textit{maxspan} \gets \textit{minspan} + \textit{degree} + 1$
            \State $\textit{active\_functions} \gets \textit{funcs}[\textit{minspan}:\textit{maxspan}]$
            \State $\textit{values} \gets [\ ]$
            \For{\textbf{each} $bfunc \in \textit{active\_functions}$}
                \State $\textit{values}.\textsc{Append}\big(bfunc(\textit{coord})\big)$
            \EndFor
            \If{$\textit{minspan} = |\textit{spans}| - 2$ \textbf{ and } $\textit{coord} = 1.0$}
                \State $\textit{values}[-1] \gets 1.0$ \Comment{Right-open end correction}
            \EndIf
            \State $\textit{dim\_cache}[\textit{idx}] \gets \{\,
                \text{``values''}\!:\! \textit{values},\;
                \text{``minspan''}\!:\! \textit{minspan},\;
                \text{``maxspan''}\!:\! \textit{maxspan}\,\}$
        \EndFor
        \State $\textit{cache}.\textsc{Append}(\textit{dim\_cache})$
    \EndFor
\EndProcedure
\end{algorithmic}
\end{figure*}

\begin{figure*}
\caption{Pseudocode for building an \mfann{} cache per outer product of basis functions.}
\label{alg:build-outer-cache}
\begin{algorithmic}[1]
\Procedure{build\_outer\_cache}{}
    \State $\textit{cache} \gets [\ ]$
    \For{$\textit{dim} \gets 0$ \textbf{to} $\textit{num\_dims}-1$}
        \State $\textit{spans} \gets \textit{spans}[\textit{dim}]$
        \State $\textit{degree} \gets \textit{degree}[\textit{dim}]$
        \State $\textit{funcs} \gets \textit{basis\_funcs}[\textit{dim}]$
        \State $\textit{dim\_cache} \gets \{\}$
        \State $\textit{idxs} \gets \textsc{Unique}\big(\textit{grid\_lines}[:, \textit{dim}]\big)$
        \For{\textbf{each} $\textit{idx} \in \textit{idxs}$}
            \State $\textit{coord} \gets \textit{get\_normalized\_coord(idx)})$
            \State $\textit{minspan} \gets \min\!\big(\textsc{BisectRight}(\textit{spans},\textit{coord}) - 1,\ |\textit{spans}| - 2\big)$
            \State $\textit{minspan} \gets \max(\textit{minspan}, 0)$
            \State $\textit{maxspan} \gets \textit{minspan} + \textit{degree} + 1$
            \State $\textit{active\_functions} \gets \textit{funcs}[\textit{minspan}:\textit{maxspan}]$
            \State $\textit{values} \gets [\ ]$
            \For{\textbf{each} $bfunc \in \textit{active\_functions}$}
                \State $\textit{values}.\textsc{Append}\big(bfunc(\textit{coord})\big)$
            \EndFor
            \If{$\textit{minspan} = |\textit{spans}| - 2$ \textbf{ and } $\textit{coord} = 1.0$}
                \State $\textit{values}[-1] \gets 1.0$ \Comment{Right-open end correction}
            \EndIf
            \State $\textit{dim\_cache}[\textit{idx}] \gets \{\,
                \text{``values''}\!:\! \textit{values},\;
                \text{``minspan''}\!:\! \textit{minspan},\;
                \text{``maxspan''}\!:\! \textit{maxspan}\,\}$
        \EndFor
        \State $\textit{cache}.\textsc{Append}(\textit{dim\_cache})$
    \EndFor

    \For{$\textit{coord\_tuple}$ \textbf{in} $\textit{grid\_lines}$}
        \For{$\textit{dim},\textit{idx}$ \textbf{in} $\textit{coord\_tuple}$}
            \State $\textit{values}, \textit{dim\_slice} \gets \textit{get\_dim\_cache}(idx, d)$
            \State $\textit{values\_list}.\textsc{Append}(\textit{values})$
            \State $\textit{slices\_list}.\textsc{Append}(\textit{dim\_slices})$
        \EndFor
        \State $\textit{outer} \gets \textsc{OUTER\_PRODUCT}(\textit{value\_list})$
        \State $\textit{outer\_cache}[\textit{coord\_tuple}] \gets \{\,
                \text{``outer''}\!:\! \textit{outer},\;
                \text{``slices''}\!:\! \textit{slices\_list}\,\}$
    \EndFor
\EndProcedure
\end{algorithmic}
\end{figure*}

\begin{figure*}
\caption{Pseudocode for building an \mfann{} cache per layer.}
\label{alg:build-layer-cache}
\begin{algorithmic}[1]
\Procedure{build\_layer\_cache}{}
    \State $\textit{cache} \gets [\ ]$
    \For{$\textit{dim} \gets 0$ \textbf{to} $\textit{num\_dims}-1$}
        \State $\textit{spans} \gets \textit{spans}[\textit{dim}]$
        \State $\textit{degree} \gets \textit{degree}[\textit{dim}]$
        \State $\textit{funcs} \gets \textit{basis\_funcs}[\textit{dim}]$
        \State $\textit{dim\_cache} \gets \{\}$
        \State $\textit{idxs} \gets \textsc{Unique}\big(\textit{grid\_lines}[:, \textit{dim}]\big)$
        \For{\textbf{each} $\textit{idx} \in \textit{idxs}$}
            \State $\textit{coord} \gets \textit{get\_normalized\_coord(idx)})$
            \State $\textit{minspan} \gets \min\!\big(\textsc{BisectRight}(\textit{spans},\textit{coord}) - 1,\ |\textit{spans}| - 2\big)$
            \State $\textit{minspan} \gets \max(\textit{minspan}, 0)$
            \State $\textit{maxspan} \gets \textit{minspan} + \textit{degree} + 1$
            \State $\textit{active\_functions} \gets \textit{funcs}[\textit{minspan}:\textit{maxspan}]$
            \State $\textit{values} \gets [\ ]$
            \For{\textbf{each} $bfunc \in \textit{active\_functions}$}
                \State $\textit{values}.\textsc{Append}\big(bfunc(\textit{coord})\big)$
            \EndFor
            \If{$\textit{minspan} = |\textit{spans}| - 2$ \textbf{ and } $\textit{coord} = 1.0$}
                \State $\textit{values}[-1] \gets 1.0$ \Comment{Right-open end correction}
            \EndIf
            \State $\textit{dim\_cache}[\textit{idx}] \gets \{\,
                \text{``values''}\!:\! \textit{values},\;
                \text{``minspan''}\!:\! \textit{minspan},\;
                \text{``maxspan''}\!:\! \textit{maxspan}\,\}$
        \EndFor
        \State $\textit{cache}.\textsc{Append}(\textit{dim\_cache})$
    \EndFor

    \For{$\textit{coord\_tuple}$ \textbf{in} $\textit{grid\_lines}$}
        \For{$\textit{dim},\textit{idx}$ \textbf{in} $\textit{coord\_tuple}$}
            \State $\textit{values}, \textit{dim\_slice} \gets \textit{get\_dim\_cache}(idx, d)$
            \State $\textit{values\_list}.\textsc{Append}(\textit{values})$
            \State $\textit{slices\_list}.\textsc{Append}(\textit{dim\_slices})$
        \EndFor
        \State $\textit{outer} \gets \textsc{OUTER\_PRODUCT}(\textit{value\_list})$
        \State $\textit{tensor} \gets \textit{build\_empty\_tensor}()$
        \State $\textit{tensor}[slices\_list] \gets \textit{outer}$
        \State $\textit{layer\_cache}[\textit{coord\_tuple}] \gets \{\,
                \text{``row''}\!:\! \textit{tensor}\,\}$
    \EndFor
\EndProcedure
\end{algorithmic}
\end{figure*}

\clearpage 

\section{Hyperparameter Experiments}
\label{appendixC}

In this ablative analysis, we explore the effect of the number of control points and the degree on fitting \mfann{} models, and how deep learning parameters (batch size and learning rate) affect these training dynamics.

For the analysis, we tested batch sizes of 16, 512, and 1080, learning rates of 0.1, 0.01, and 0.001, control points of 30, 60, and 90, and degrees of 2, 3, and 4. This gave us 81 experiments per dataset, for a total of 324 experiments. The complete results can be regenerated with the code in the supplementary material. 

We selected 72 experiments to demonstrate the trends observed in the complete results. In \autoref{fig:degree_ncpts_0.01_combined}, we show the RMSE throughout training for each degree-number~of~control~points pair at a batch size of 16 and a learning rate of 0.01. A learning rate schedule to reduce the learning rate by a factor of 10 after a plateau of 10 epochs was also used. In the PolySinc panels, we see a clear stratification of RMSE by the number of control points used to train the model. Then, within each group of models, we observe a small benefit from a lower degree. In the Sinc panel (top-left), it is harder to discern a trend, but it appears that a lower number of control points improves the RMSE.

To examine whether the trend in the Sinc data is a product of underfitting, we repeated the analysis with the same experimental setup but with a learning rate of 0.1 (see \autoref{fig:degree_ncpts_0.1_combined}). Again, in the Polysinc datasets, we see stratification by the number of control points. At a higher learning rate, we see much tighter bounds between changes in degree. In the Sinc dataset (top-left), we see faster convergence at the higher learning rate, with the better models now having more control points. 

At lower numbers of control points (e.g., 30), we see that increasing the degree improves the model's accuracy. As the number of control points increases, this trend may no longer hold.

\begin{figure*}[htb]
\centering
\setlength{\tabcolsep}{2pt} %
\renewcommand{\arraystretch}{2} %
\begin{tabular}{cc}
\subcaptionbox{Sinc\label{subfig:sinc_0.01}}{\includegraphics[width=0.48\textwidth]{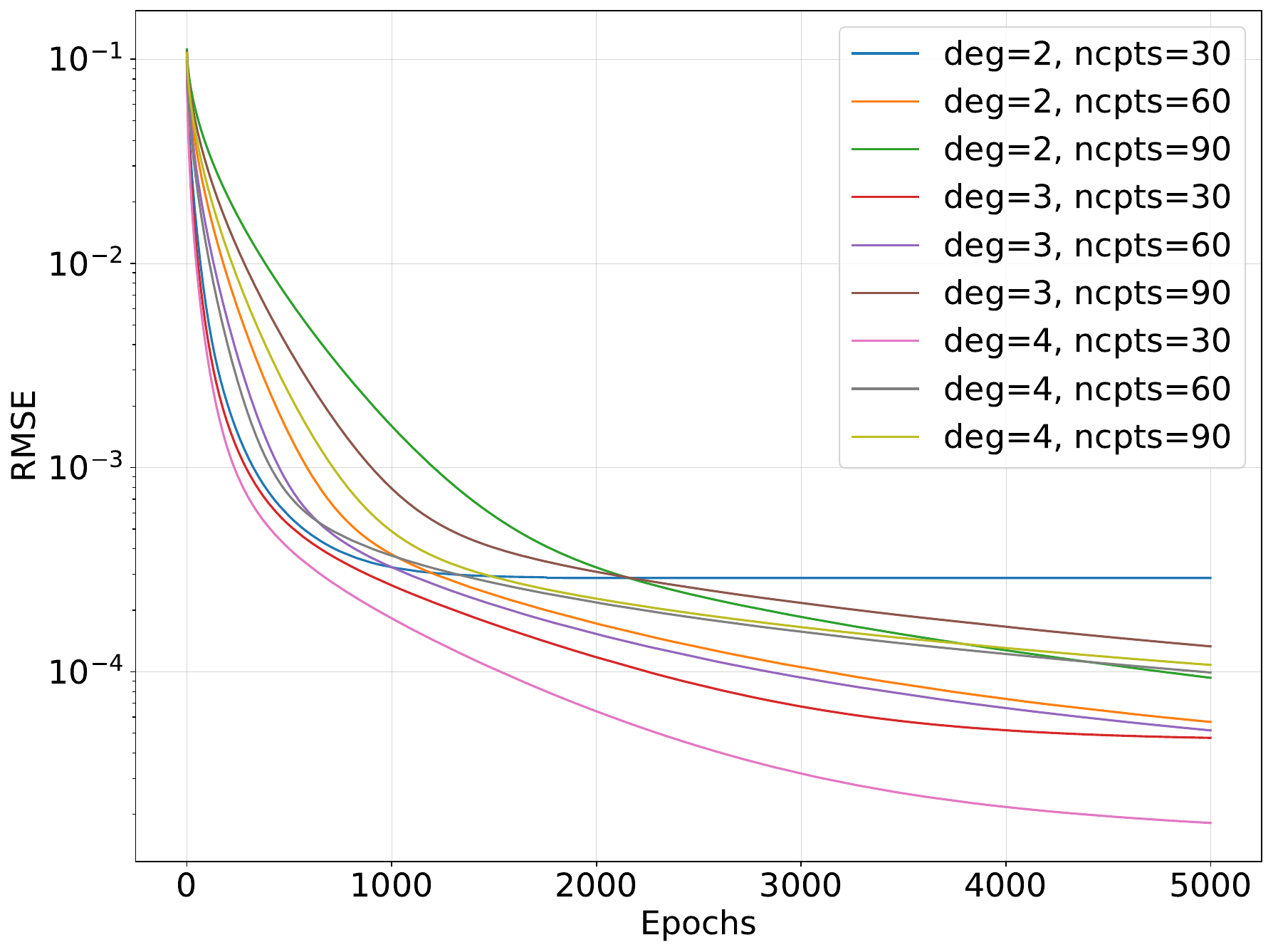}} &
\subcaptionbox{PSinc 1\label{subfig:psinc1_0.01}}{\includegraphics[width=0.48\textwidth]{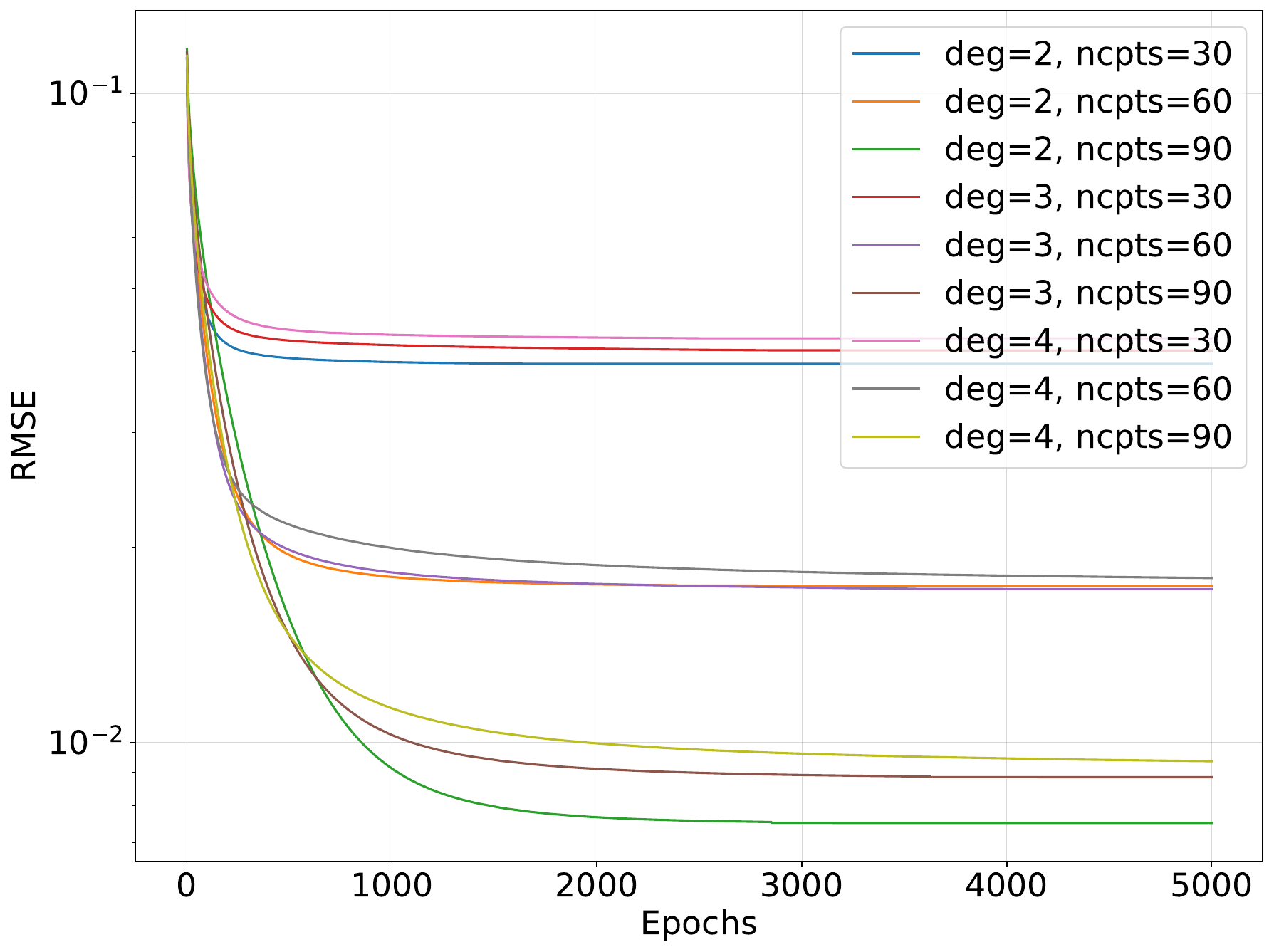}} \\
\subcaptionbox{PSinc 2\label{subfig:psinc2_0.01}}{\includegraphics[width=0.48\textwidth]{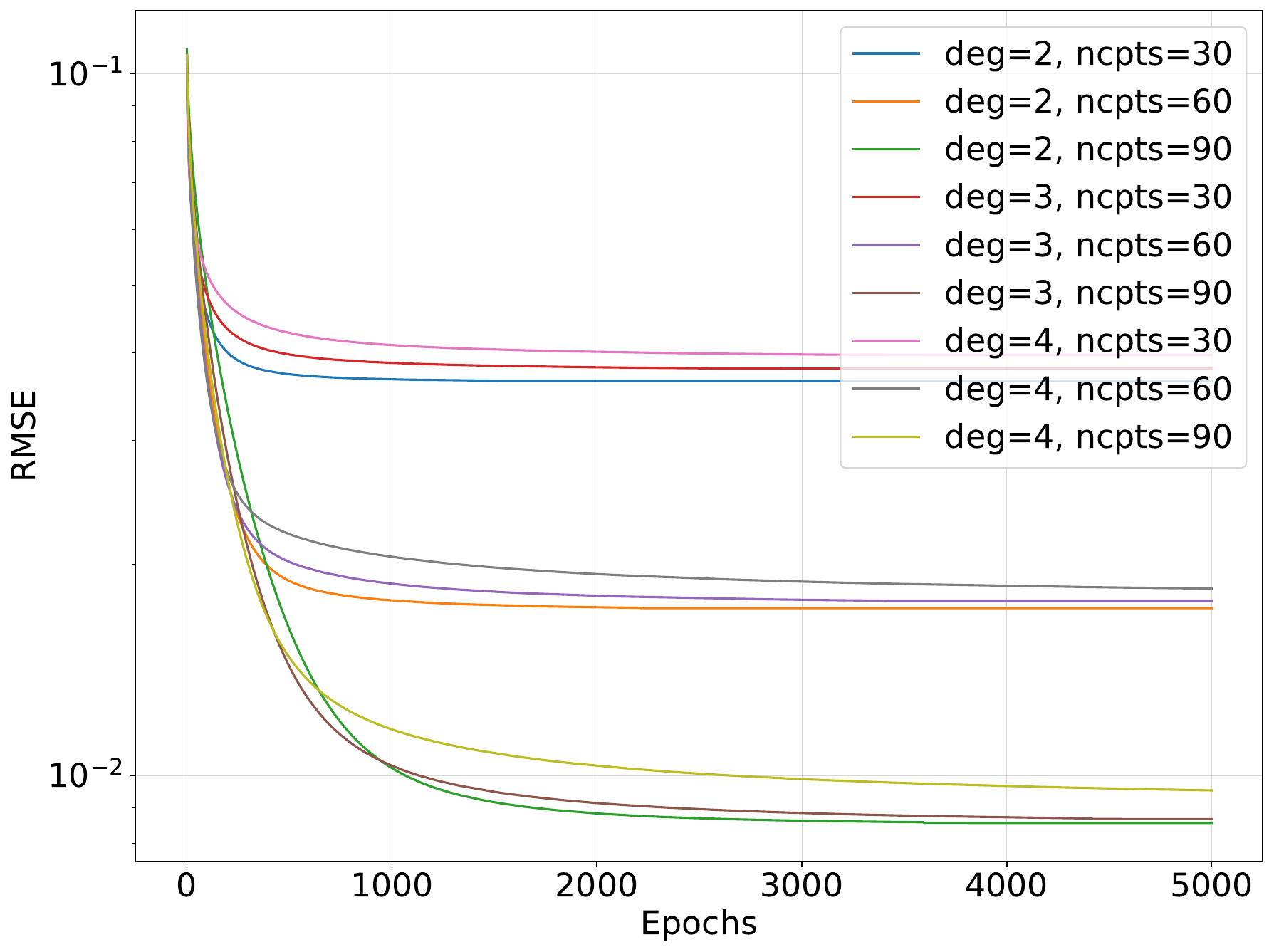}} &
\subcaptionbox{PSinc 3\label{subfig:psinc3_0.01}}{\includegraphics[width=0.48\textwidth]{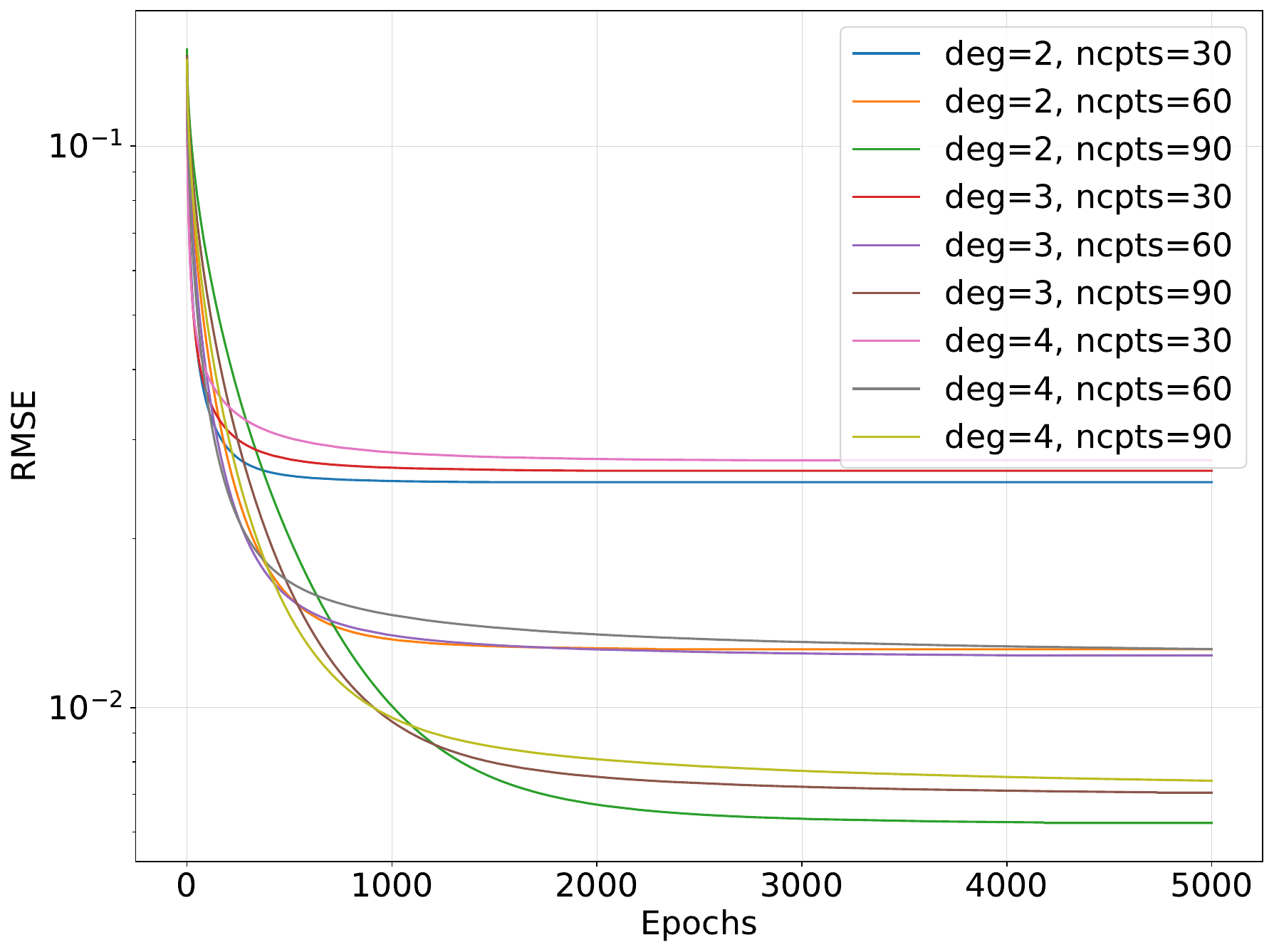}} \\
\end{tabular}
\caption{RMSE per epoch during training of \mfann{} with a varying number of control points and degrees. Each experiment has a batch size of 16 and a learning rate of 0.01. Each panel represents results from one of the analytical datasets.}
\label{fig:degree_ncpts_0.01_combined}
\end{figure*}

\begin{figure*}[t]
\centering
\setlength{\tabcolsep}{2pt} %
\renewcommand{\arraystretch}{2} %
\begin{tabular}{cc}
\subcaptionbox{Sinc\label{subfig:sinc}}{\includegraphics[width=0.48\textwidth]{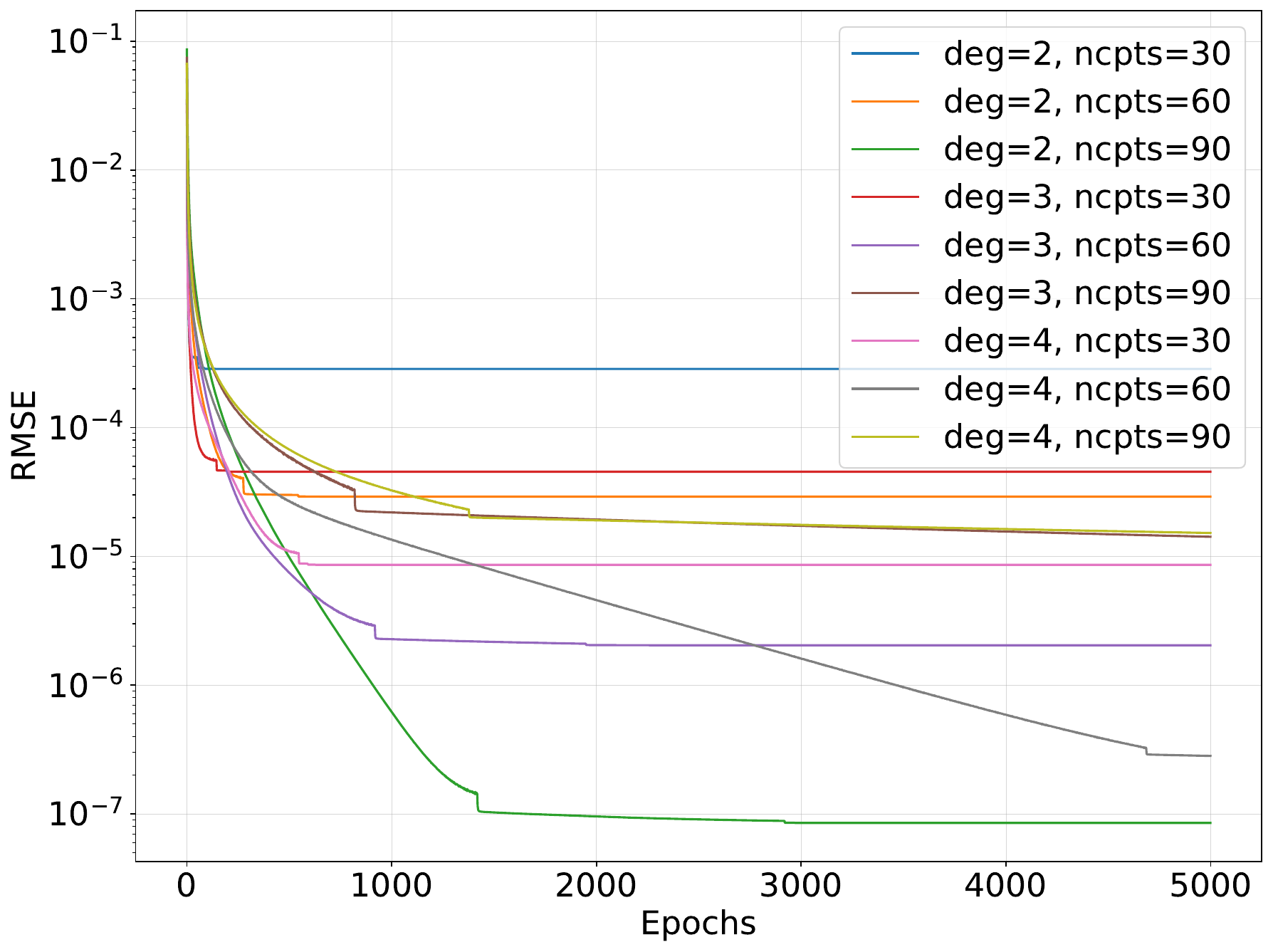}} &
\subcaptionbox{PSinc 1\label{subfig:psinc1}}{\includegraphics[width=0.48\textwidth]{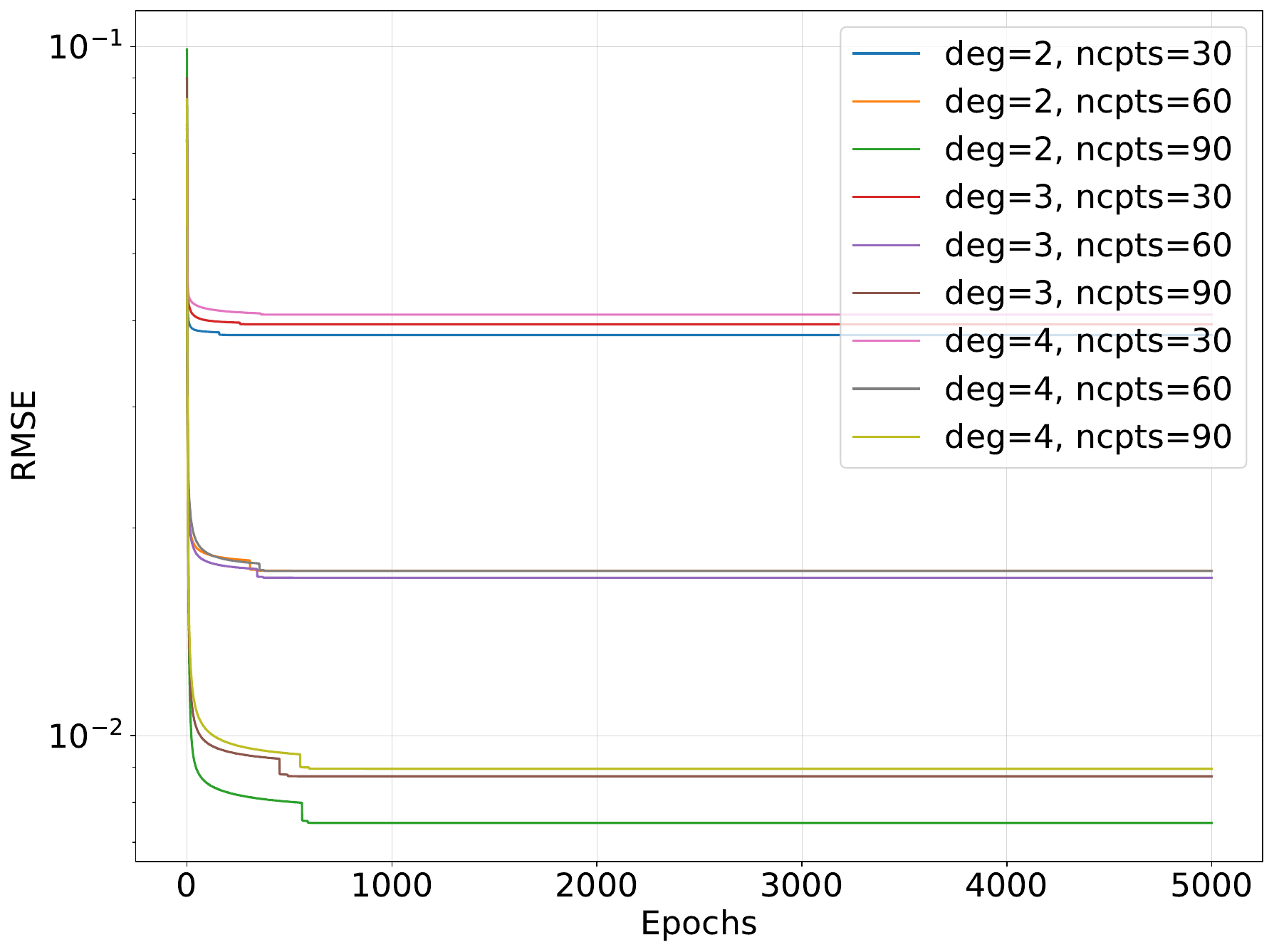}} \\
\subcaptionbox{PSinc 2\label{subfig:psinc2}}{\includegraphics[width=0.48\textwidth]{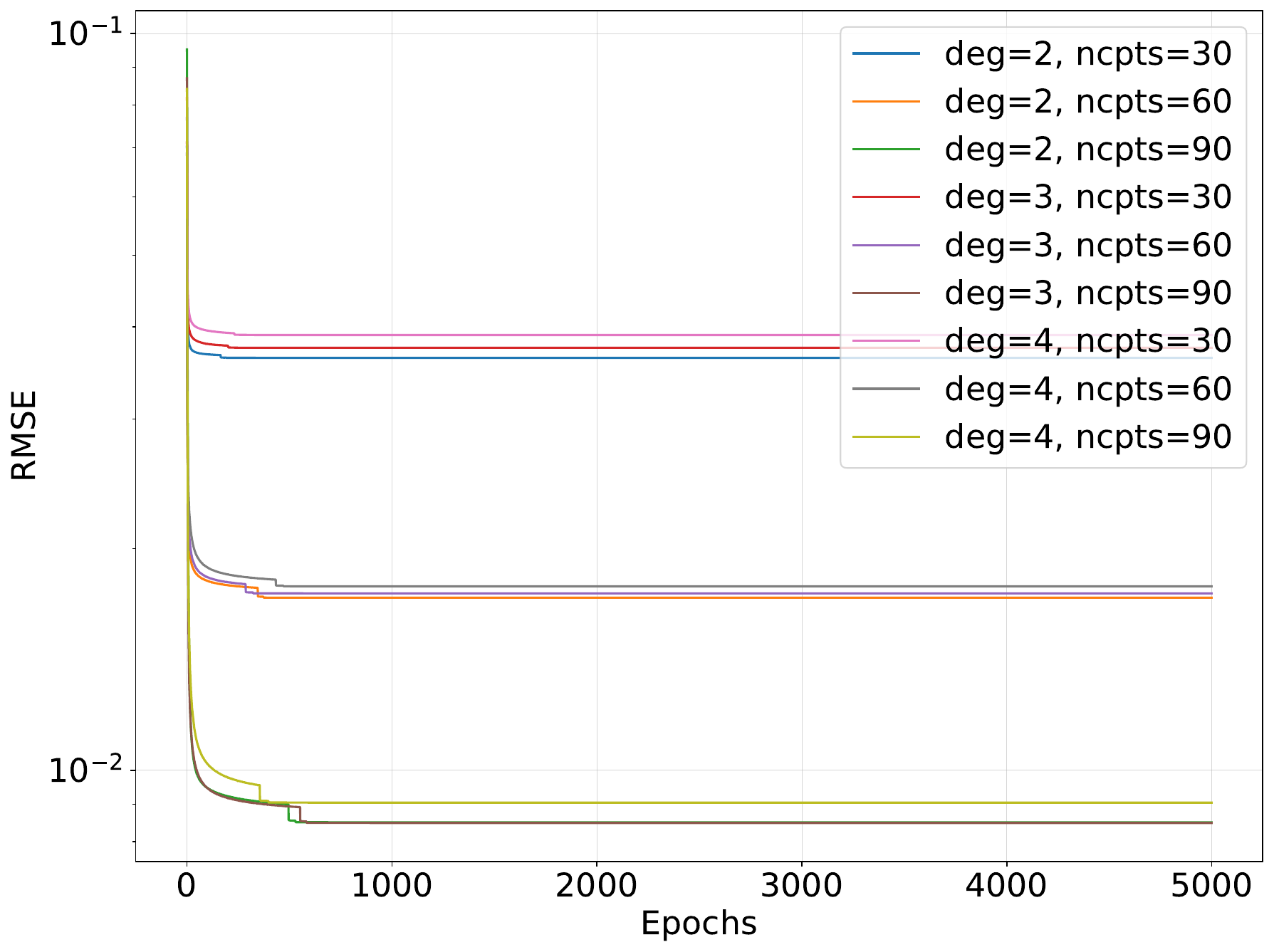}} &
\subcaptionbox{PSinc 3\label{subfig:psinc3}}{\includegraphics[width=0.48\textwidth]{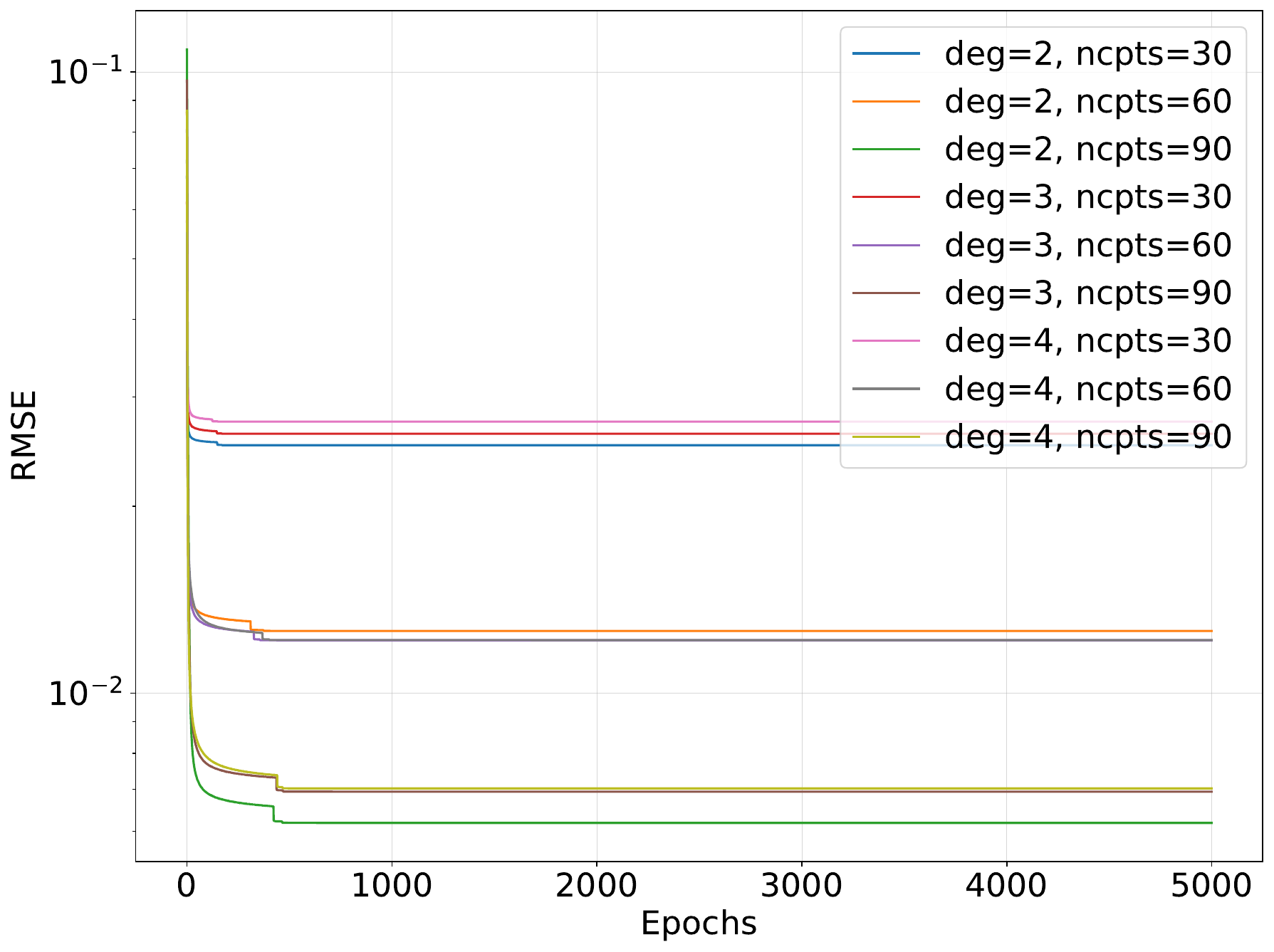}} \\
\end{tabular}
\caption{RMSE per epoch during training of \mfann{} with a varying number of control points and degrees. Each experiment has a batch size of 16 and a learning rate of 0.1. Each panel represents results from one of the analytical datasets.}
\label{fig:degree_ncpts_0.1_combined}
\end{figure*}

\clearpage 

\section{Learning Rate Schedules}
\label{appendixD}

Below, we highlight the effect of the learning rate scheduler on \mfann{} training. We look at the impact of these schedulers across optimizers and datasets. 

In \autoref{fig:rmse_by_optimizer_sinc2d_no_sched}, we revisit the optimizer experiments with Sinc (left). We repeat this experiment with a learning rate scheduler that reduces the learning rate by an order of magnitude after a plateau of 10 epochs (right). While this learning rate schedule is detrimental to the RMSE of SGD and Adadelta, it improves accuracy and convergence speed for all the other optimizers.

In \autoref{fig:scheduler_combined}, we look at the final RMSE of training runs across optimizers and datasets. We see schedulers degrade the performance of SGD and Adadelta across all datasets. For the Polysinc datasets, schedulers are less critical than for Sinc, as they have a mixed impact on final RMSE. Across datasets, Adagrad performs well, with or without the additional scheduler. 

\begin{figure*}[htb]
    \centering
    \includegraphics[width=0.45\linewidth]{figures/graphics/rmse_by_optimizer_sinc2d.pdf}
    \includegraphics[width=0.45\linewidth]{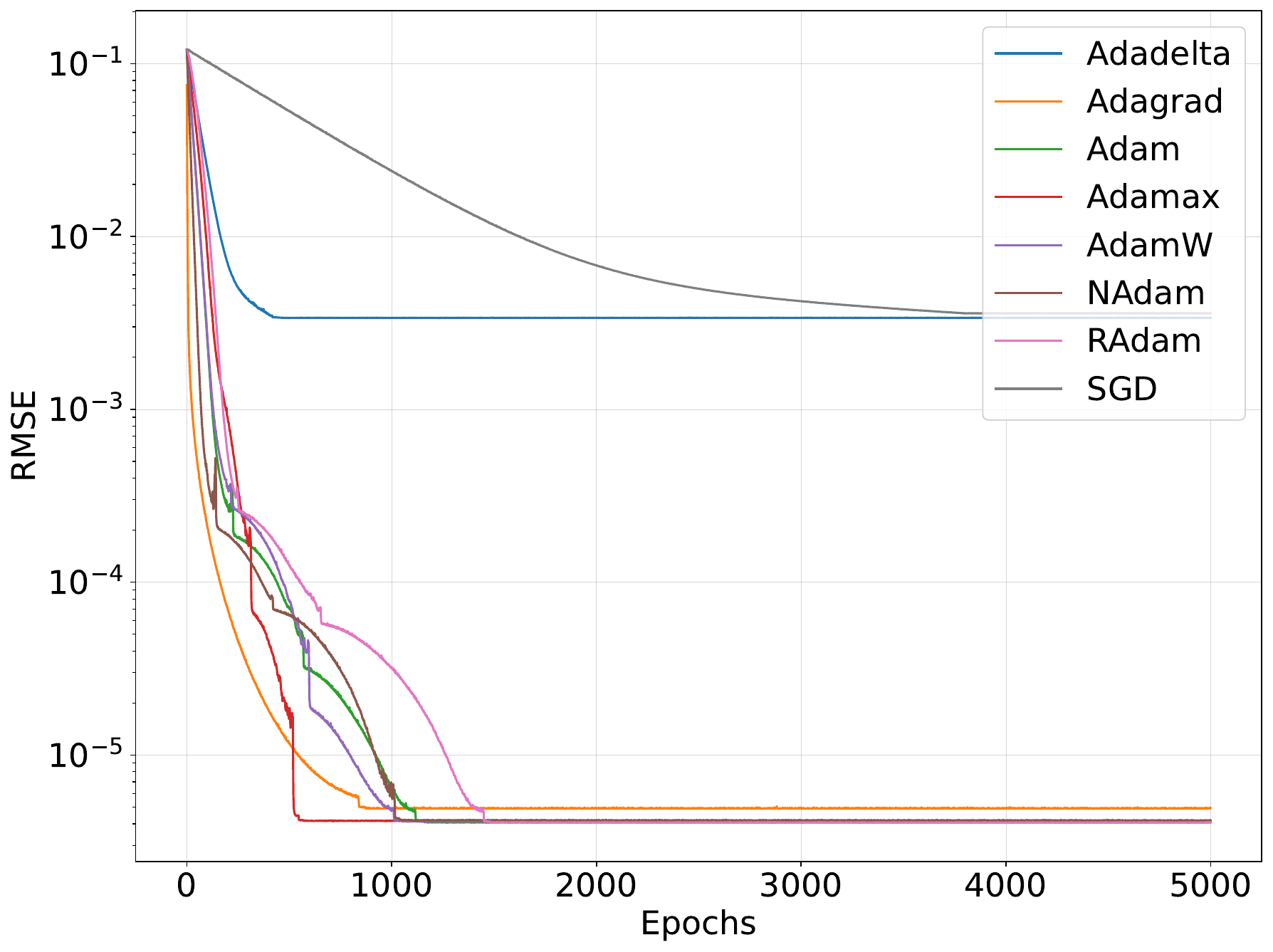}
    \caption{
        RMSE for each epoch during training of various optimizers on the Sinc dataset. We show the effect of learning rate schedules (right) on training dynamics of MFANN when compared to runs without a learning rate schedule (left).
    }
    \label{fig:rmse_by_optimizer_sinc2d_no_sched}
\end{figure*}

\begin{figure*}[t]
\centering
\setlength{\tabcolsep}{2pt} %
\renewcommand{\arraystretch}{2} %
\begin{tabular}{cc}
\subcaptionbox{Sinc\label{subfig:scheduler_sinc}}{\includegraphics[width=0.48\textwidth]{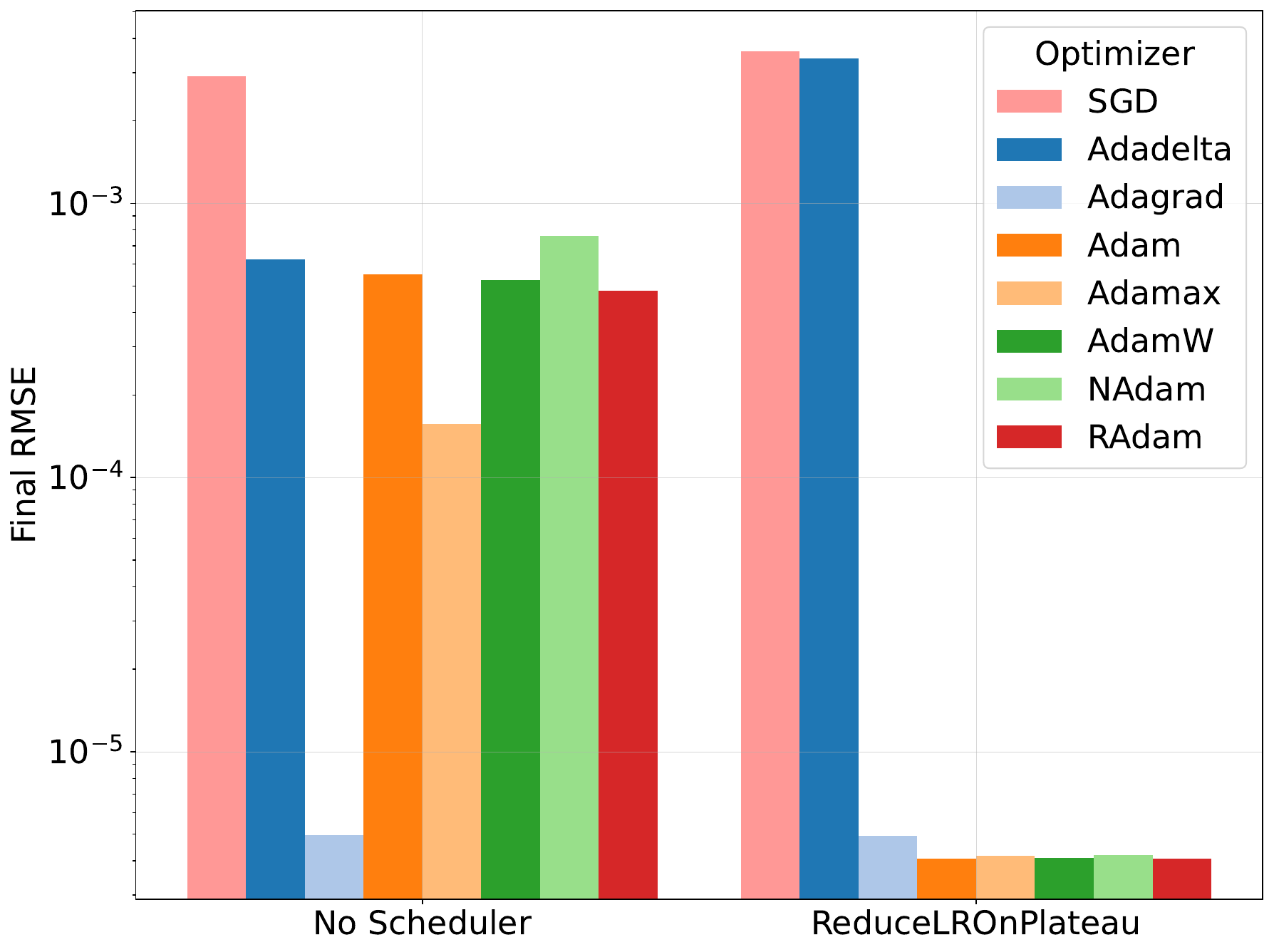}} &
\subcaptionbox{PSinc 1\label{subfig:scheduler_psinc1}}{\includegraphics[width=0.48\textwidth]{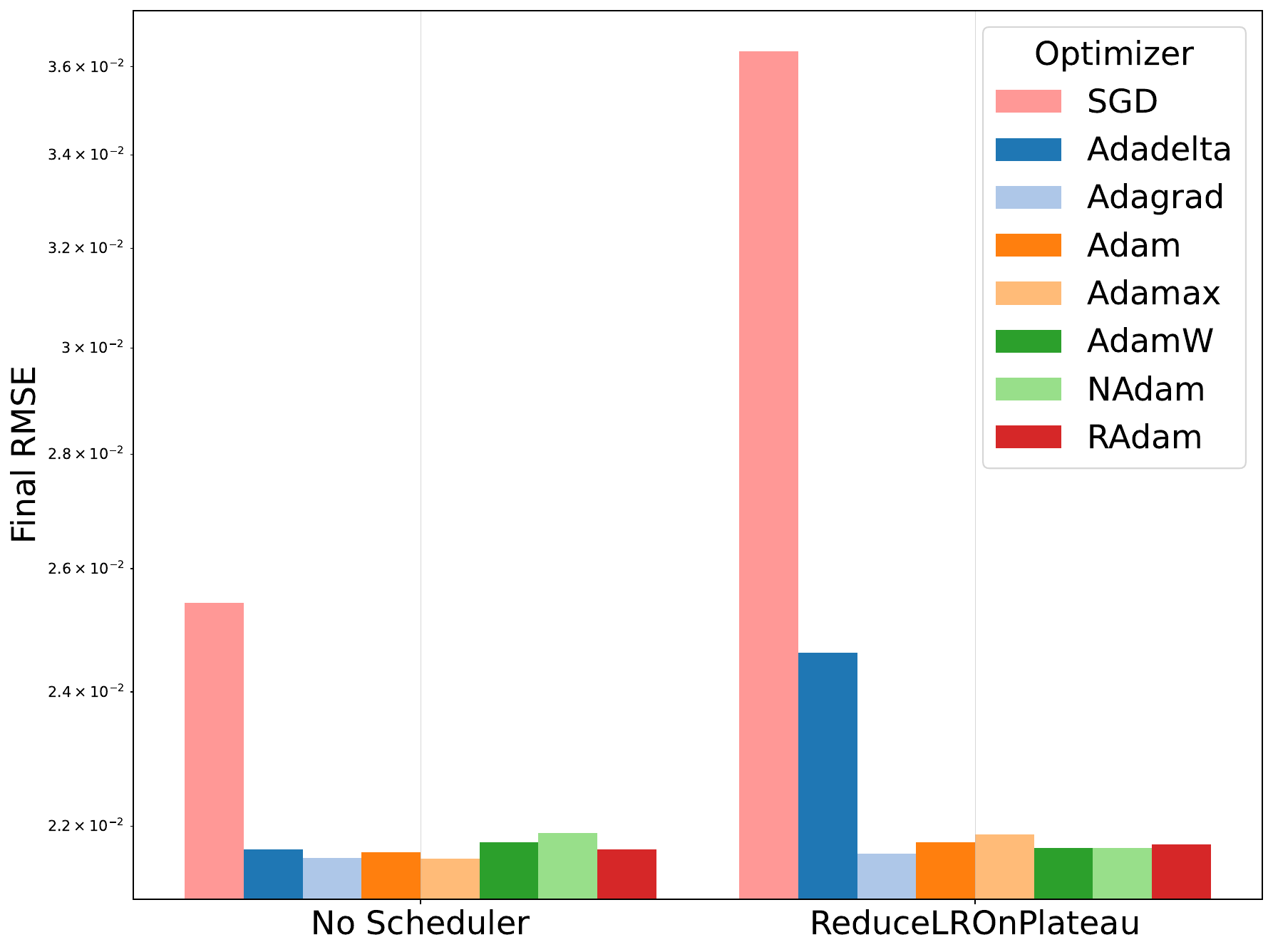}} \\
\subcaptionbox{PSinc 2\label{subfig:scheduler_psinc2}}{\includegraphics[width=0.48\textwidth]{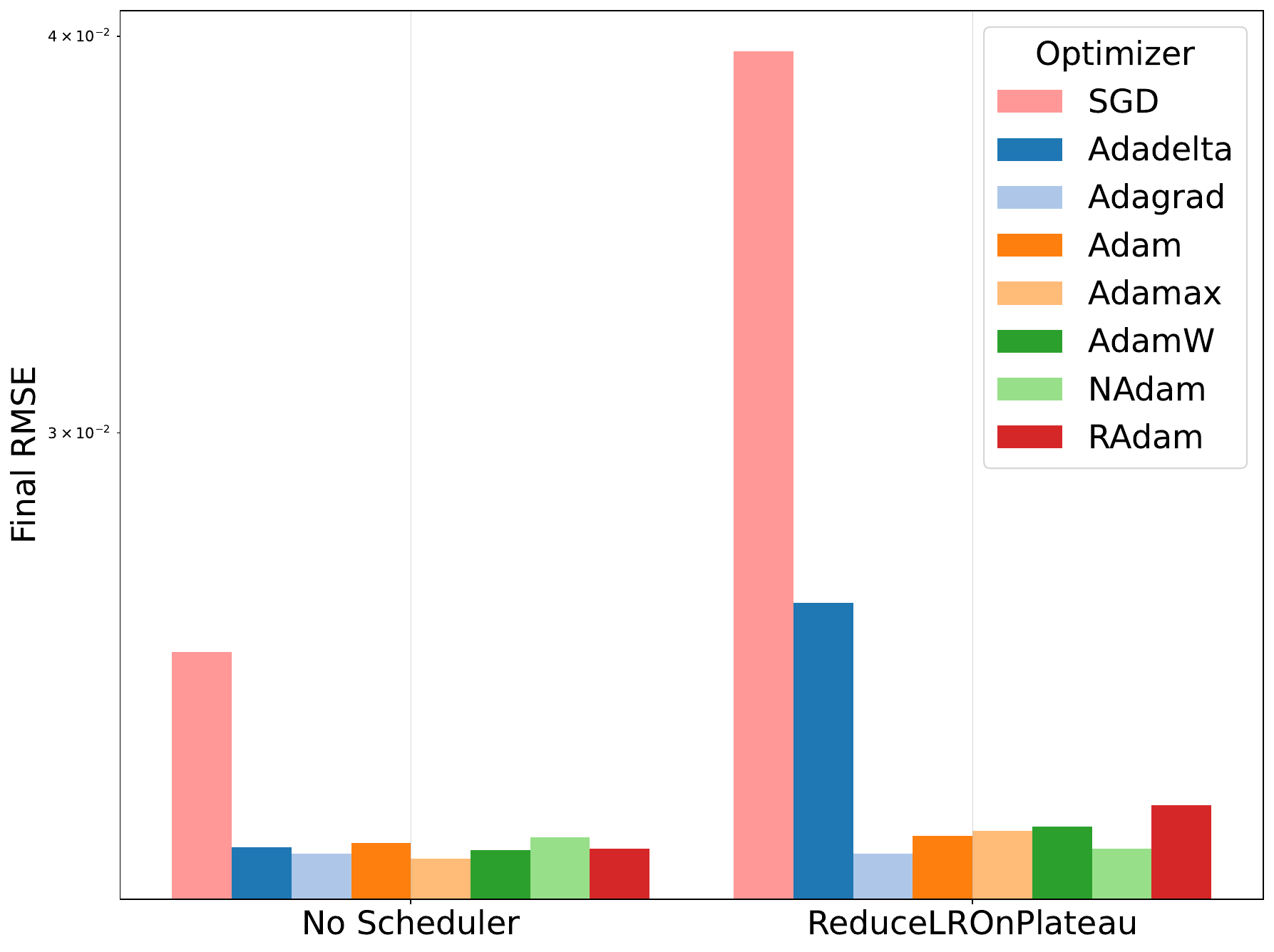}} &
\subcaptionbox{PSinc 3\label{subfig:scheduler_psinc3}}{\includegraphics[width=0.48\textwidth]{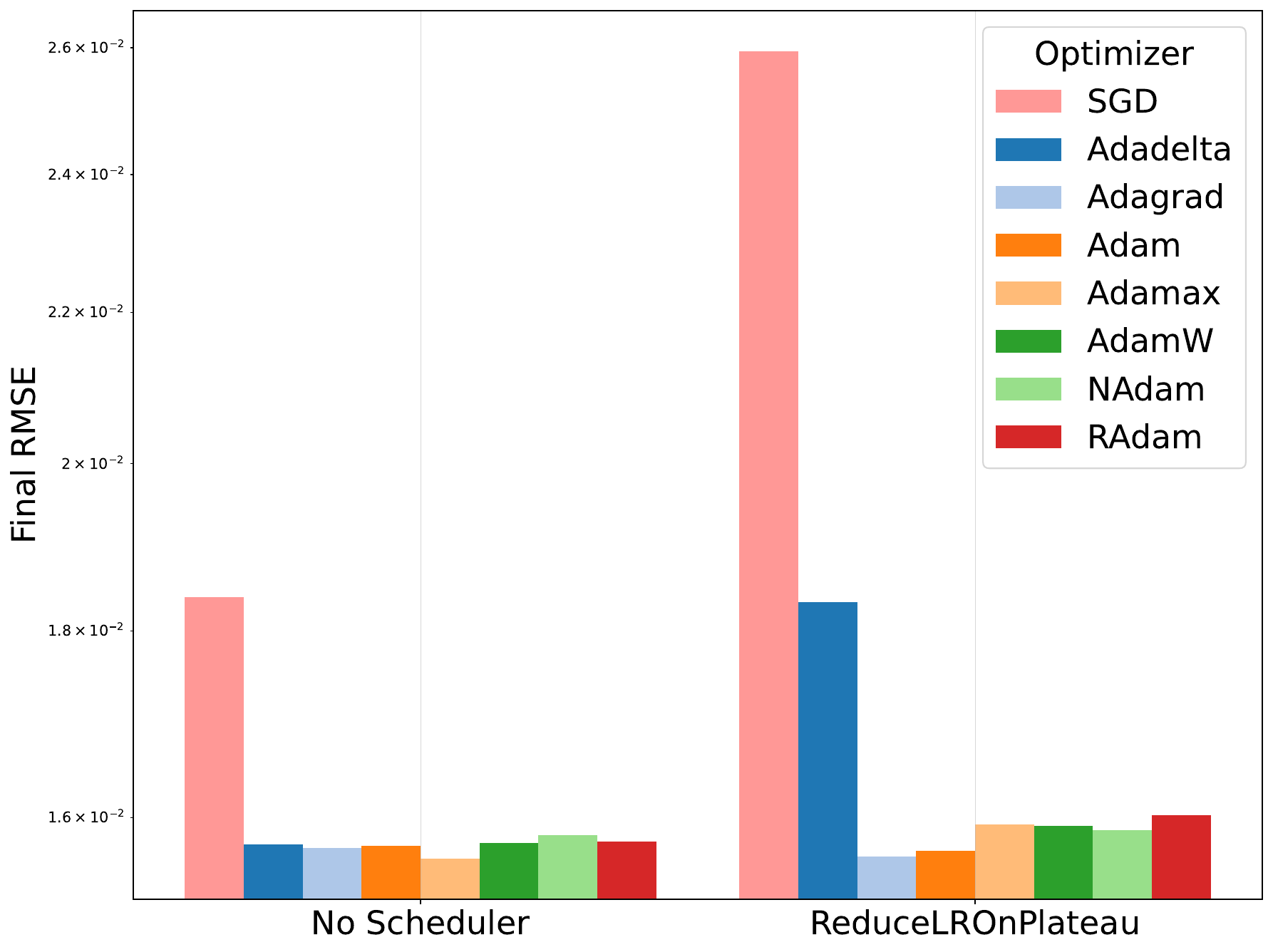}} \\
\end{tabular}
\caption{
    Final RMSE with and without a learning rate scheduler across datasets. For each experiment batch size was 512, degree 3, and 50 control points.
}
\label{fig:scheduler_combined}
\end{figure*}

\clearpage

\section{Experimental Details}
\label{appendixE}

\textbf{Analytic functions.} With $S(u) = \sin(u)/u$ and $S(0) = 1$, the four functions are
\begin{align*}
\text{Sinc:}\quad & f(x,y) = S(x)\,S(y),\\
\text{Psinc1:}\quad & f(x,y) = S\big((x+1)^2+(y-1)^2\big) + S\big((x-1)^2+(y+1)^2\big),\\
\text{Psinc2:}\quad & f(x,y) = S\big(x^2+y^2\big) + S\big(2(x-2)^2+(y+2)^2\big),\\
\text{Psinc3:}\quad & f(x,y) = S\big(\sqrt{x^2+y^2}\big) + S\big(2(x-2)^2+(y+2)^2\big),
\end{align*}
each sampled on a $100\times100$ grid over $[-4\pi, 4\pi]^2$. Inputs are scaled to $[0,1]$ for \mfann{}, the knot domain of its B-splines, and to $[-1,1]$ for the other models; outputs are not scaled. All models are trained in float64 with a mean squared error loss, and we report the RMSE on the training grid.

\textbf{Model comparison.} \autoref{tab:model-settings} lists the models compared in \autoref{tab:model-comparison}. Their training settings are given in the caption of \autoref{tab:model-comparison}.

\begin{table}[htb]
    \centering
    \caption{Models in the comparison of \autoref{tab:model-comparison}, with their numbers of trainable parameters.}
    \label{tab:model-settings}
    \begin{tabular}{llr}
        \toprule
        Model & Architecture & Parameters \\
        \midrule
        \mfann{} & $90\times90$ quadratic B-splines, linear output with bias & 8,101 \\
        MLP & 3 hidden layers of 256 units, ReLU & 132,609 \\
        F-MLP & 64 Gaussian random Fourier frequencies ($\sigma = 3$), then the MLP & 164,865 \\
        SIREN & 2 sine layers of 256 units ($\omega_0 = 30$), linear output & 66,817 \\
        WIRE & 3 layers of 256 units with Gabor activations ($\omega_0 = 30$, $\sigma = 10$), linear output & 132,609 \\
        F-INR & per axis, an MLP with 2 hidden layers of 256 units (SiLU) and 64 outputs; & 165,569 \\
         & the outputs are multiplied elementwise and combined linearly & \\
        \bottomrule
    \end{tabular}
\end{table}

\ifneurips
\clearpage
\fi

\end{document}